\documentclass{spherelab}

\usepackage{mathtools}
\usepackage{float}
\usepackage{enumitem}
\usepackage{etoc}
\usepackage{fvextra}
\usepackage{algorithm}
\usepackage{algorithmic}
\usepackage[capitalize,noabbrev]{cleveref}

\usepackage[toc,page,header]{appendix}
\usepackage{minitoc}

\renewcommand \thepart{}
\renewcommand \partname{}

\usepackage{tcolorbox}

\input{researchquestion.tex}

\newcolumntype{Y}{>{\centering\arraybackslash}X}
\newcommand{\tablestyle}[1]{\centering\setlength{\tabcolsep}{#1}}
\colorlet{OursRow}{Gray}
\newcommand{\reported}[1]{\underline{#1}}
\newcommand{\modelcite}[1]{~{\scriptsize\cite{#1}}}

\newcommand{\best}[1]{\textbf{#1}}
\newcommand{\deemph}[1]{\textcolor{spheremuted}{#1}}

\title[PixelWorld]{Physically Consistent Video\\Generation with Pixel Programming}
\runningtitle{PixelWorld}
\author[1,2]{Siyuan Ma}
\author[3,4]{Ruotian Peng}
\author[5,2]{Yuntian Wang}
\author[2]{YuAn Wang}
\author[6]{Yu Qi}
\makeatletter\gappto\slab@names{\\}\makeatother
\author[5]{Wenqian Zhang}
\author[7]{Feiyang Liu}
\author[8]{Cheng Ye}
\author[9]{Yixuan Ye}
\author[10]{Yatian Pang}
\author[1]{Siyuan Wang}
\author[5]{Zhen Liu}
\author[3]{Yandong Wen}
\author[1]{Weiyang Liu}
\affiliation[1]{CUHK}
\affiliation[2]{ByteDance}
\affiliation[3]{Westlake University}
\affiliation[4]{ZJU}
\affiliation[5]{CUHK-SZ}
\affiliation[6]{NEU}
\affiliation[7]{SCUT}
\affiliation[8]{UCSD}
\affiliation[9]{CSU}
\affiliation[10]{NVIDIA}

\abstract{Video generators produce visually realistic videos, yet still struggle with physical consistency.
To better model physics, recent hybrid approaches decouple 3D simulation from diffusion rendering, but 3D scene construction can distort geometry or materials and downstream diffusion can still alter the prescribed motion.
We observe that LLMs can write code not only to model a scene and its physical dynamics, but also to directly output the resulting RGB frames.
Building on this observation, we introduce \textbf{PixelWorld}, a simple, training-free framework for \emph{pixel programming}, in which an LLM writes and executes Python code to compute scene dynamics and output raw RGB frames directly, without external physics engines, 3D renderers, or diffusion models.
Across 9 benchmarks covering physical video, embodied video, and image tasks, PixelWorld with GPT-6.3-Astra outperforms all compared diffusion and hybrid baselines on primary metrics. Evaluating 14 LLMs on the physical video tasks further shows that multiple LLM backbones broadly surpass existing video generators, while PixelWorld consistently outperforms both Blender and Blender-guided diffusion in controlled comparisons with GPT-6.2-Sol.
Notably, PixelWorld can achieve lower generation costs than commercial video APIs, and with GPT-6.3-Astra still outperforms video diffusion baselines even without visual tokens.
Our work establishes pixel programming as a simple, general paradigm for physical world modeling with LLMs directly in pixel space.
}

\makeatletter
\metadata[\slab@linkicon{\faGlobe}Project]{\href{https://spherelab.ai/PixelWorld}{\nolinkurl{spherelab.ai/PixelWorld}}}
\metadata[\slab@linkicon{\faGithub}GitHub]{\href{https://github.com/Sphere-AI-Lab/PixelWorld}{\nolinkurl{github.com/Sphere-AI-Lab/PixelWorld}}}
\makeatother

\begin{document}

\maketitle
\doparttoc
\faketableofcontents

\begin{figure}[H]
\centering
\vspace{.75mm}
\includegraphics[width=.96\linewidth]{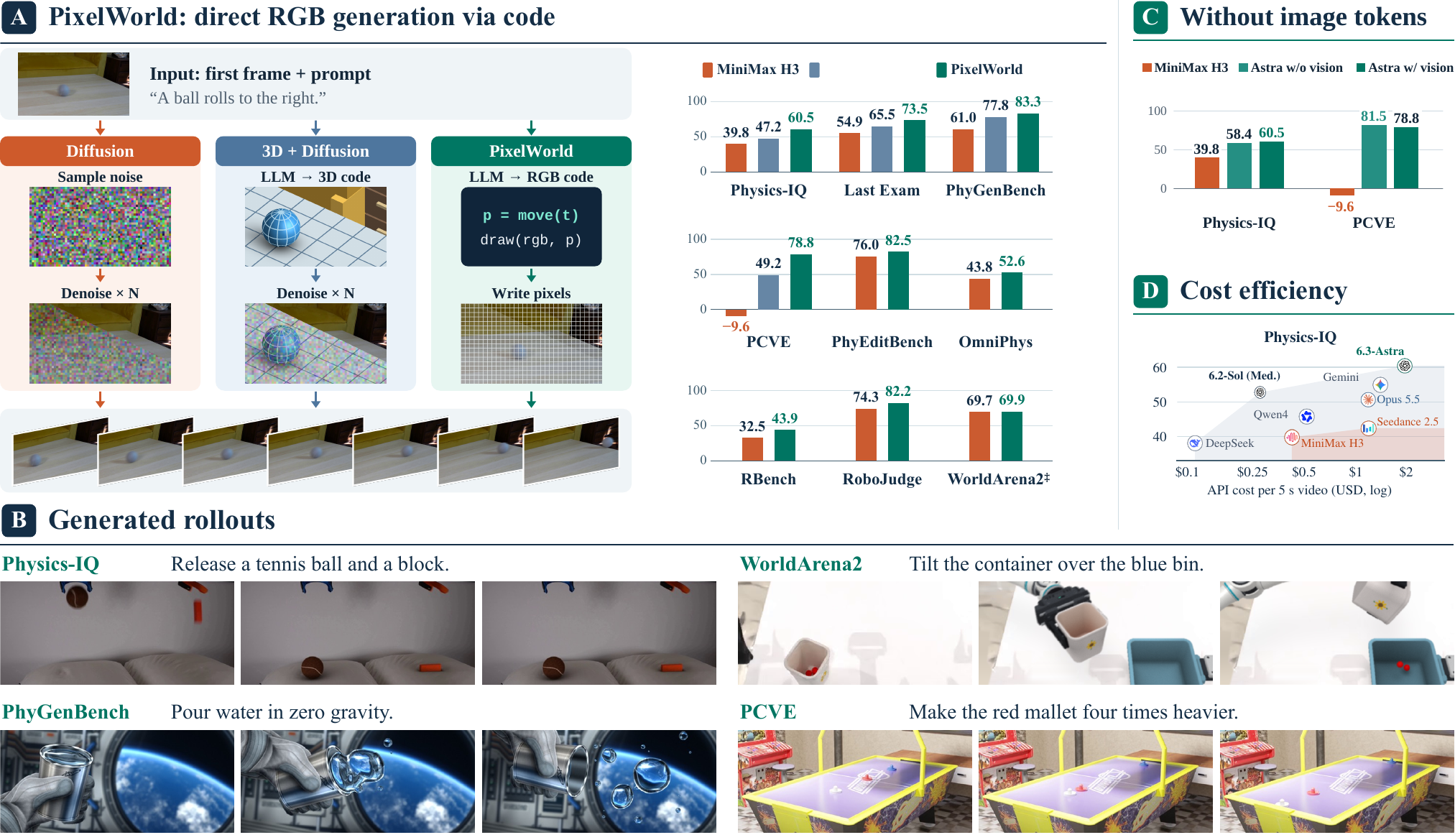}
\vspace{.5mm}
\caption{\textbf{PixelWorld programs motion and appearance  using pixels in Python.} (A) Overall pipelines and results (Hybrid: best per benchmark; MiniMax H3 Image on images; $^{\ddagger}$local 11/15 average). (B) Rollouts. (C) GPT-6.3-Astra with and without image tokens. (D) Physics-IQ vs.\ accepted-session API cost. Scores are rescaled for better presentation.}
\label{fig:framework}
\vspace{-5.5mm}
\end{figure}

\section{Introduction}

\looseness=-1 Modern video generators, spanning diffusion~\cite{ho2022videodiffusion,openai2024worldsimulators,nvidia2025cosmos}, flow-based~\cite{wan22,minimaxh3,seedance25}, autoregressive~\cite{kondratyuk2024videopoet,bruce2024genie}, and unified multimodal models~\cite{chameleon2024,wang2024emu3,zhou2025transfusion,xie2025showo}, now produce visually realistic videos. Yet evaluations on physical benchmarks reveal that these models still struggle with physical consistency~\cite{huang2024vbench,motamed2025physicsiq,meng2024phygenbench,gao2026lastexam,lin2026phyground,ma2026robojudge,li2026worldarena2,qi2026mme}.

\looseness=-1 Recent efforts seek to bridge this gap by bringing large language models (LLMs) into the generation loop, leveraging their physical, spatial, and embodied reasoning capabilities~\cite{wang2023newton,chow2025physbench,shen2025phyx,qi2026bear}. One approach uses LLMs for prompt enhancement and scene planning~\cite{lian2024lvd,lin2024videodirectorgpt,xue2025phyt2v}, yet text-level guidance alone cannot enforce precise spatial or temporal dynamics inside a neural video model. To model physics more explicitly, hybrid methods pair an LLM with a 3D engine. The LLM writes a Blender program that constructs and animates the scene, and a diffusion model then synthesizes the final frames from the simulation~\cite{lv2024gpt4motion,li2026videococo}. However, constructing a real-world scene in a 3D engine is constrained by the granularity and flexibility of 3D scene modeling, often distorting geometry or fine-grained materials. Even given an accurate simulation, the downstream diffusion model may still alter the prescribed motion or background details~\cite{huang2026prowbench,liu2026anygamerenderer,huang2026generativeworldrenderer,li2026physvideo}.

\looseness=-1 Meanwhile, programmatic vision research shows that LLMs can generate visual content directly in code, spanning 2D vector graphics such as SVG~\cite{chen2025symbolicgraphics,rodriguez2025starvector,yang2025omnisvg,qwen2026svg}, 3D CAD assets~\cite{chen2025symbolicgraphics,zhang2026funcad}, and scripted animations or synthetic environments~\cite{chen2026code2videocompass,diao2026vibevideo,tang2025proggen}. Yet real-world observations arrive as raw RGB pixels rather than graphic primitives, requiring physical dynamics and natural pixel appearance to be modeled together. This motivates a central research question:

\begin{tcolorbox}[myquote]
    \centering\textit{Can LLMs simulate the physical world by directly manipulating pixels?}
\end{tcolorbox}%

We study physical world simulation through the generation of physically plausible videos.
To this end, we introduce \emph{pixel programming}, a simple, training-free paradigm in which an LLM writes and executes Python code to compute scene dynamics and output raw RGB frames directly, without external physics engines, 3D renderers, or diffusion models. Rather than prescribing a fixed pipeline, our framework \textbf{PixelWorld} allows the LLM to determine how to model each task based on a prompt and an optional visual reference. For instance, the LLM may reuse and composite observed pixels when a reference image or video is available, or construct scene geometry and lighting from scratch when only text is provided. Within an isolated workspace, the LLM iteratively writes, executes, inspects, and refines its program. This flexible programming paradigm naturally unifies text-to-video generation, image-to-video generation, embodied video generation, video editing, and image generation and editing within a single evaluation framework (see Figure~\ref{fig:framework}).

A similar shift toward code-based generation can be observed in robotics. While diffusion and flow-based models have become a popular choice for learning robot policies~\cite{chi2023diffusionpolicy,ze2024dp3,black2024pi0}, a growing body of work has explored combining LLM-generated instructions or code with low-level visuomotor or diffusion policies~\cite{belkhale2024rth,yin2025codediffuser,peschl2025codetoaction,shi2025hirobot}. Going further along this spectrum, coding-agent approaches allow LLMs to directly synthesize executable policies for robot control and manipulation, eliminating the need for diffusion-based action heads altogether~\cite{liang2023codeaspolicies,huang2024rekep,jia2026agentaspolicy,jiang2026pixelcodepolicy,lin2026pat}. PixelWorld can be viewed as a natural generalization of such a paradigm shift to physically consistent video generation.

In summary, our contributions are listed below:
\begin{itemize}[leftmargin=*,nosep,itemsep=0.3em]
\item We introduce \emph{pixel programming}, a simple, training-free paradigm for video and image generation and editing in which an LLM writes and executes Python code to compute scene dynamics and output raw RGB frames directly.
\item We build \textbf{PixelWorld}, an isolated coding-agent framework and evaluation suite covering 14 LLMs and 9 benchmarks across physical video, embodied video, and image tasks. Under this protocol, \mbox{GPT-6.3-Astra} outperforms all compared diffusion and hybrid baselines on primary metrics across all 9 benchmarks; multiple LLM backbones broadly surpass existing video generators on physical video tasks, and pixel programming consistently outperforms both Blender and Blender-guided diffusion in controlled comparisons with GPT-6.2-Sol.
\item Through systematic ablations and capability analyses, we show that pixel programming can achieve lower generation costs than commercial video APIs, retains accuracy above video diffusion baselines with GPT-6.3-Astra even without visual tokens, and correlates closely with the underlying LLM's general capabilities.
\end{itemize}

\section{Related Work}

\paragraph{Physical consistency in video generation.}
\looseness=-1 Diffusion~\cite{ho2022videodiffusion,openai2024worldsimulators,nvidia2025cosmos}, flow-based~\cite{wan22,minimaxh3,seedance25,bfl2026flux3}, autoregressive~\cite{kondratyuk2024videopoet,bruce2024genie}, and unified~\cite{chameleon2024,wang2024emu3,zhou2025transfusion,xie2025showo} visual models have substantially advanced visual quality, yet evaluations reveal persistent physical errors in general~\cite{huang2024vbench,bansal2025videophy,meng2024phygenbench,motamed2025physicsiq,kang2025howfar,li2025worldmodelbench,gao2026lastexam,yue2026videophysedit,lin2026phyground,qi2026mme} and embodied~\cite{hu2025ewmbench,deng2026rbench,li2026worldarena2,ma2026robojudge} video generation.
Recent methods improve physical plausibility through physics-aware supervision~\cite{zhang2025diffphy} or preference optimization~\cite{zhao2026phyworld}, but still generate videos with learned neural decoders.
In contrast, pixel programming is a form of visual generation in which an LLM writes and executes Python code to compute scene dynamics and output raw RGB frames directly.

\paragraph{Physics-guided and hybrid video generation.}
\looseness=-1 Beyond LLM-based prompt enhancement, planning, and tool-using diffusion editing~\cite{lian2024lvd,lin2024videodirectorgpt,xue2025phyt2v,yu2026aurora} or inference-time reward selection~\cite{yuan2026wmreward}, one line of work combines 2D or 3D scene representations with physics simulators~\cite{xie2024physgaussian,liu2024physgen,chen2025physgen3d,yue2026videophysedit,inviscid2026laplace}. Another uses LLMs or coding agents to generate 3D scene scripts and executable world states, including 3D- and code-guided diffusion pipelines such as VideoCoCo~\cite{li2026videococo}, Coda-DaVinci~\cite{ji2026codadavinci}, and Program2Video~\cite{dutt2026program2video} alongside related scene-coding frameworks~\cite{lv2024gpt4motion,wang2026videocoder,wei2026videoeditingcoding,liang2026codevideomodel,ji2026codev,huang2026domino}, as well as code world models such as Code World Model~\cite{chen2026codeworldmodel,wang2026cwm2}, Programmable World Model~\cite{huang2026pwm}, and FastCWM~\cite{wu2026fastcwm} paired with 3D engines or generative video and flow models~\cite{huang2026generativeworldrenderer,liu2026anygamerenderer,gu2026anyflow}.
However, 3D scene construction can distort geometry or materials, and downstream diffusion renderers can still alter the prescribed motion or background~\cite{huang2026prowbench,li2026physvideo,ye2026mind}.
Pixel programming unifies dynamics and RGB synthesis in a single executable program.

\paragraph{Programmatic visual generation and reasoning.}
\looseness=-1 Prior programmatic vision works use LLMs to write tool-use programs for visual reasoning~\cite{gupta2023visualprogramming,suris2023vipergpt,hu2024visualsketchpad,qiu2025symbolicgraphics,wang2026visual}, generate symbolic 2D graphics such as SVG~\cite{qiu2025symbolicgraphics,chen2025symbolicgraphics,rodriguez2025starvector,yang2025omnisvg,qwen2026svg}, evaluate general-purpose scripted video generation as in Code2Video-Compass~\cite{chen2026code2videocompass} and VibeVideoBench~\cite{diao2026vibevideo}, or synthesize symbolic transition models and external 3D simulator scripts~\cite{tang2024worldcoder,wang2026codeasworlds,yu2026videocos,shao2026physcodegym,zhang2026real2simlab}.
Moving closer to raw pixels, PixelBench~\cite{zhang2026pixelbench} studies low-resolution pixel grids in text and ProgGen~\cite{tang2025proggen} synthesizes executable dynamics and RGB renderers for synthetic environments, yet both remain confined to stylized or low-resolution domains rather than photographed real-world scenes.
Concurrently, \emph{Code as Pixels}~\cite{du2026codeaspixels} edits decoded intermediate pixels within an image diffusion loop; \emph{Code-Native Visual Intelligence}~\cite{zhang2026codenative} explores standalone pixel programs for traditional computer vision tasks and general image generation; and \emph{Solve Vision with Code}~\cite{deng2026solvevision} uses coding agents to generate answer videos for visual reasoning.
In contrast, PixelWorld brings standalone pixel programming to physically consistent video and image generation in real-world scenes.

\section{PixelWorld: Benchmarking Pixel Programming of LLMs for Video Generation}
\label{sec:method}

\subsection{Pixel Programming}
\label{sec:method-formulation}\label{sec:method-loop}
We define \emph{pixel programming} as visual generation in which an LLM writes and executes Python code to compute scene dynamics and output raw RGB frames directly, without external physics engines, 3D renderers, or diffusion models. \textbf{PixelWorld} implements this paradigm through the training-free coding-agent loop in Algorithm~\ref{alg:pixelworld}.

\looseness=-1 Each task is specified by $\tau = (q, X, s)$, comprising a text prompt $q$, optional visual inputs $X$, and an output specification $s$ defining resolution $H\times W$, frame count $T$, and frame rate. A single interface unifies all evaluated settings: $X$ is the initial frame for image-to-video and embodied video generation, the source video or image for editing, and $\varnothing$ for text-only generation, with $T=1$ for still images. Given task $\tau$, an LLM $\mathcal{M}_\theta$ acts within an iterative coding-agent loop $\mathcal{A}_\theta$ to synthesize an executable Python program $P$ that directly outputs RGB frames:
\begin{equation}
P = \mathcal{A}_\theta( \tau), \qquad
Y = \mathrm{Exec}(P; \tau),
\label{eq:pixelworld}
\end{equation}
where $Y = (Y_0, \ldots, Y_{T-1})$ and $Y_t \in \{0,\ldots,255\}^{H \times W \times 3}$.

\begin{algorithm}[H]
\caption{Pixel programming in PixelWorld}
\label{alg:pixelworld}
\small
\renewcommand{\algorithmicrequire}{\textbf{Input:}}
\renewcommand{\algorithmicensure}{\textbf{Output:}}
\begin{algorithmic}[1]
\REQUIRE Task $\tau=(q,X,s)$, LLM $\mathcal{M}_\theta$, max attempts $K$, token budget $B$
\ENSURE Valid RGB output $Y$ and program $P$, or failure
\FOR{$k = 1, \ldots, K$}
    \STATE $\mathcal{H} \gets \{(q, X, s)\}; \; P, Y \gets \varnothing$
    \WHILE{not finished and output tokens $< B$}
        \STATE Sample action $a \gets \mathcal{M}_\theta( \mathcal{H})$
        \STATE \textbf{if} $a = \textsc{Edit}$ \textbf{then} $P \gets \mathrm{Edit}(P, a); \; Y \gets \varnothing; \; \mathcal{H} \gets \mathcal{H} \cup \{a\}$
        \STATE \textbf{else if} $a = \textsc{Exec}$ \textbf{then} $Y \gets \mathrm{Exec}(P; \tau); \; \mathcal{H} \gets \mathcal{H} \cup \{(a, \text{console log})\}$
        \STATE \textbf{else if} $a = \textsc{Inspect}$ \textbf{then} $\mathcal{H} \gets \mathcal{H} \cup \{(a, \mathrm{Inspect}(a; X, Y))\}$
    \ENDWHILE
    \STATE \textbf{if} $\mathrm{Valid}(Y; s)$ \textbf{then return} $(Y, P)$
\ENDFOR
\STATE \textbf{return} failure
\end{algorithmic}
\end{algorithm}

In Algorithm~\ref{alg:pixelworld}, the agent revises $P$ with $\textsc{Edit}$, executes it to obtain candidate frames $Y$ and console logs with $\textsc{Exec}$, and examines input or rendered frames with $\textsc{Inspect}$ before concluding the session. The isolated, offline Python workspace provides standard numerical and image-processing libraries including NumPy, SciPy, OpenCV, and Pillow, allowing programs to implement kinematics, geometric projection, and pixel compositing directly. Across all tasks, including text-to-video generation, the workspace excludes network access, pretrained vision or video models, external simulators such as MuJoCo or PyBullet, and external 3D tools such as Blender. The submission check $\mathrm{Valid}(Y; s)$ verifies only output formatting, initial-frame consistency where applicable, and workspace compliance.

\subsection{An Illustrative Example}
\label{sec:method-dynamics}\label{sec:method-case}
\begin{figure}[t!]
\centering
\vspace{-1.5mm}
\includegraphics[width=0.96\textwidth]{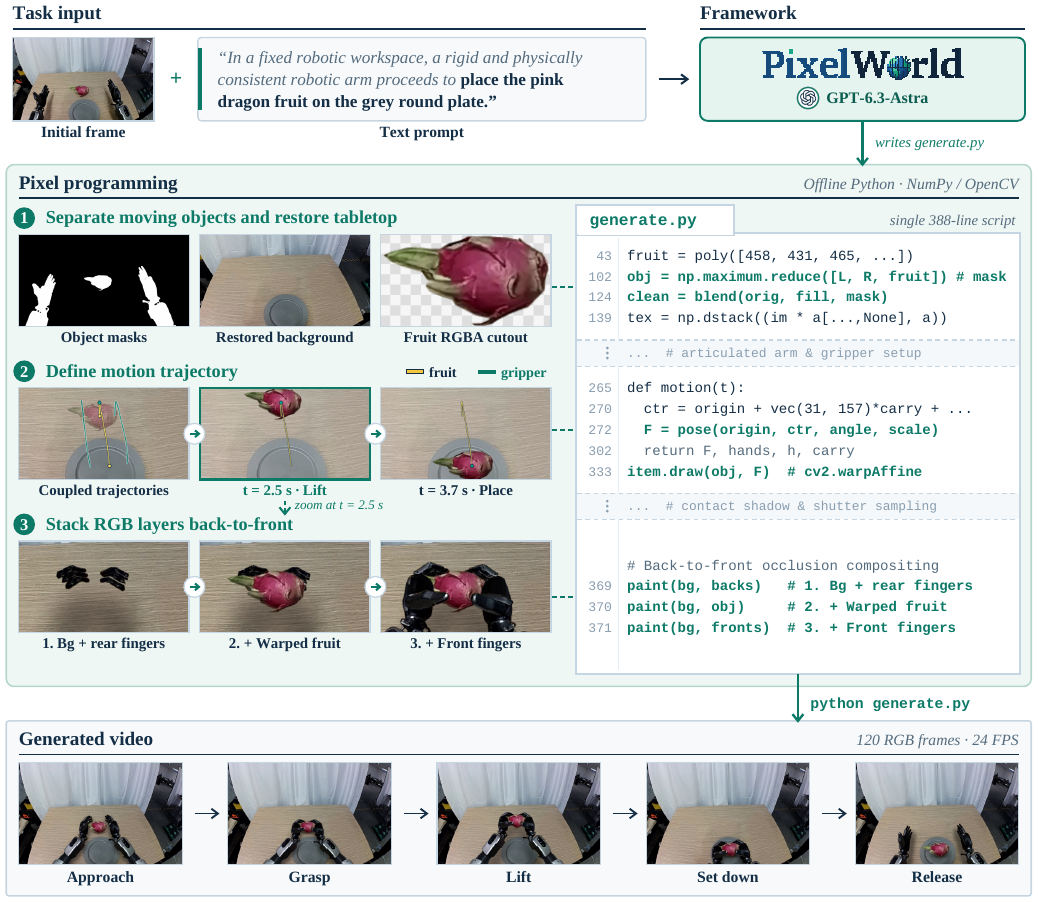}
\caption{\textbf{Illustrative pixel programming pipeline.} Given an initial frame and instruction, the LLM writes Python code to segment moving objects and restore the background, compute coupled rigid-body trajectories, and composite RGB layers back-to-front across frames.}
\label{fig:pipeline}
\vspace{-1.5mm}
\end{figure}

Figure~\ref{fig:pipeline} illustrates pixel programming on a robot grasping task from RoboJudge~\cite{ma2026robojudge}, in which the agent receives an initial tabletop photograph and an instruction to place a dragon fruit onto a plate. The synthesized program first segments the hands and fruit from the input frame and reconstructs the exposed tabletop from surrounding pixels. At each timestep, it updates a shared motion state and applies the same rigid transformation to the fruit and its grip points to maintain contact throughout lift and transport, then composites the rear fingers, fruit, and front fingers back-to-front so occlusion stays consistent. Observed surface textures remain intact while contact and depth ordering are enforced explicitly in code.
\FloatBarrier

\begin{table}[t!]
\centering
\renewcommand{\arraystretch}{1.10}
\setlength{\tabcolsep}{11.5pt}
{\footnotesize%
\begin{tabular}{lcccc}
 & \multicolumn{2}{c}{\textbf{Image-to-Video (I2V)}} & \textbf{Text-to-Video (T2V)} & \textbf{Video Editing (V2V)} \\
\textbf{Method} & \textbf{Physics-IQ}$\uparrow$ & \textbf{Last Exam}$\uparrow$ & \textbf{PhyGenBench}$\uparrow$ & \textbf{PCVE}$\uparrow$ \\
\shline
\multicolumn{5}{l}{\textit{Video generation baselines}} \\
FLUX 3 Large~\cite{bfl2026flux3} & \reported{51.11} & \deemph{--} & \deemph{--} & \deemph{--} \\
Cosmos 3 Super~\cite{cosmos3super} & \reported{42.68} & \reported{42.46} & \deemph{--} & \deemph{N/A} \\
Seedance 2.5~\cite{seedance25} & \reported{42.43} & \reported{57.76} & \deemph{--} & \reported{$-0.087$} \\
MiniMax H3~\cite{minimaxh3} & \reported{39.79} & \reported{54.89} & \reported{0.610} & \reported{$-0.096$} \\
Wan 2.2-14B~\cite{wan22} & \reported{32.20} & \reported{35.66} & \deemph{--} & \deemph{N/A} \\
Wan 2.2 TI2V-5B~\cite{wan22} & \deemph{--} & \deemph{--} & \reported{0.540} & \deemph{N/A} \\
Wan 2.1-VACE~\cite{wan21vace} & \deemph{--} & \deemph{--} & \deemph{--} & \reported{$-0.042$} \\
\midrule
\multicolumn{5}{l}{\textit{Hybrid baselines (prior work)}} \\
Claude + Blender + Seedance 2.5~\cite{ji2026codadavinci} & \deemph{--} & \reported{65.52}$^{\dagger}$ & \deemph{--} & \deemph{N/A} \\
Coda-DaVinci + Seedance 2.5~\cite{ji2026codadavinci} & \deemph{--} & \reported{60.77}$^{\dagger}$ & \deemph{--} & \deemph{N/A} \\
VideoCoCo + Seedance 2.5~\cite{li2026videococo,ji2026codadavinci} & \deemph{--} & \reported{59.37}$^{\dagger}$ & \deemph{--} & \deemph{N/A} \\
Video-Coder-9B + MiniMax H3~\cite{wang2026videocoder} & \deemph{--} & \deemph{--} & \reported{0.670} & \deemph{N/A} \\
VideoCoCo + OmniWeaving~\cite{li2026videococo} & \deemph{--} & \deemph{--} & \reported{0.560} & \deemph{N/A} \\
VideoPhysEdit + Wan-Move~\cite{yue2026videophysedit} & \deemph{N/A} & \deemph{N/A} & \deemph{N/A} & \reported{0.492} \\
\midrule
\multicolumn{5}{l}{\textit{Controlled baselines (ours)}} \\
GPT-6.2-Sol~\cite{oai62as} + Blender & 42.36$^{\dagger}$ & 45.96$^{\dagger}$ & 0.769 & 0.323 \\
GPT-6.2-Sol~\cite{oai62as} + Blender + MiniMax H3$^{\ddagger}$ & 47.16$^{\dagger}$ & 51.52$^{\dagger}$ & 0.778 & 0.098 \\
\midrule
\multicolumn{5}{l}{\textit{PixelWorld (pixel programming)}} \\
\rowcolor{Gray} GPT-6.3-Astra~\cite{oai63astra} & \best{60.46} & \best{73.54} & \best{0.833} & \best{0.788} \\
\rowcolor{Gray} Gemini Hydrogen~\cite{gemini4hydrogen} & 54.93 & 62.47 & \best{0.833} & 0.746 \\
\rowcolor{Gray} GPT-6.2-Astra~\cite{oai62as} & 54.04 & 69.57 & 0.831 & 0.745 \\
\rowcolor{Gray} GPT-6.2-Sol~\cite{oai62as} & 52.71 & 69.52 & 0.826 & 0.729 \\
\rowcolor{Gray} Claude Opus 5.5~\cite{opus55} & 50.70 & 61.72 & 0.826 & 0.670 \\
\rowcolor{Gray} GPT-6.1-Sol~\cite{oai61sol} & 48.39 & 67.60 & 0.823 & 0.709 \\
\rowcolor{Gray} Qwen4 Max~\cite{qwen4max} & 45.88 & 72.13 & 0.810 & 0.616 \\
\rowcolor{Gray} MiniMax M4~\cite{minimaxm4} & 44.96 & 60.71 & 0.821 & 0.628 \\
\rowcolor{Gray} Kimi K3~\cite{kimik3} & 43.78 & 56.99 & 0.784 & 0.451 \\
\rowcolor{Gray} GPT-5.6-Sol~\cite{oai56} & 41.47 & 55.80 & 0.803 & 0.312 \\
\rowcolor{Gray} DeepSeek-V4.1-Flash~\cite{dsv41flash} & 38.16 & 61.50 & 0.719 & 0.235 \\
\rowcolor{Gray} Hunyuan HY4~\cite{tencenthy4} & 37.69 & 45.42 & 0.780 & 0.265$^{*}$ \\
\rowcolor{Gray} GPT-5.6-Terra~\cite{oai56} & 37.68 & 58.83 & 0.781 & 0.280 \\
\rowcolor{Gray} GPT-5.6-Luna~\cite{oai56} & 36.53 & 47.88 & 0.733 & 0.229 \\
\end{tabular}}

\caption{\textbf{Physical video generation and editing.} Bold marks the best score; \mbox{underlined} scores are from prior evaluations. $^{\dagger}$Omits the frame-0 pixel-fidelity gate. $^{\ddagger}$Uses MiniMax H3 Turbo. $^{*}$Includes failed submissions scored as 0.}
\label{tab:main}\label{tab:last-exam}\label{tab:phygen-main}\label{tab:pcve-main}
\end{table}

\section{Experimental Setup}
\label{sec:setup}

\paragraph{Tasks and datasets.}
PixelWorld covers nine benchmarks across three task families.
\emph{Physical video generation and editing} spans four settings: from a single initial frame, \textbf{Physics-IQ}~\cite{motamed2025physicsiq,radsch2026physicsiqverified} compares predicted motion against recorded continuations via its Verified score, while \textbf{World Models' Last Exam}~\cite{gao2026lastexam} measures quantitative adherence to physical laws alongside scene consistency. From text alone, \textbf{PhyGenBench}~\cite{meng2024phygenbench} evaluates physical commonsense across mechanics, optics, thermal, and material phenomena with PhyGenEval. Given a source video and a counterfactual edit to mass, friction, or another physical attribute, \textbf{PCVE-RigidBench} (hereafter \textbf{PCVE})~\cite{yue2026videophysedit} uses the Physical Editing Score, where positive values move toward the counterfactual target and negative values underperform the unedited video.
\emph{Embodied video generation} conditions on an initial scene image and a robot instruction across \textbf{RBench}~\cite{deng2026rbench} for action execution and task completion, \textbf{RoboJudge}~\cite{ma2026robojudge} for physical adherence and instruction alignment, and \textbf{WorldArena~2.0} (hereafter \textbf{\mbox{WorldArena2}})~\cite{li2026worldarena2} across 1,000 episodes covering interaction quality, physical dynamics, and visual consistency.
\emph{Physical image generation and editing} evaluates single-frame predictions on \textbf{OmniPhys}~\cite{xu2026omniphys}, whose Joint score requires satisfying every physical constraint in a text prompt, and \textbf{\mbox{PhyEditBench}}~\cite{guo2026phyeditbench}, whose TypeE Overall score rewards physically plausible edits that leave all unedited background regions intact.

\paragraph{LLM backbones and baselines.}
\looseness=-1 We evaluate 14 multimodal LLMs across the GPT~\cite{oai56,oai61sol,oai62as,oai63astra}, Claude~\cite{opus55}, Gemini~\cite{gemini4hydrogen}, Qwen~\cite{qwen4max}, MiniMax~\cite{minimaxm4}, Kimi~\cite{kimik3}, DeepSeek~\cite{dsv41flash}, and Hunyuan~\cite{tencenthy4} families.
Comparisons span standalone video generators (MiniMax H3~\cite{minimaxh3}, Cosmos 3 Super~\cite{cosmos3super}, Wan~\cite{wan21vace,wan22}, FLUX 3 Large~\cite{bfl2026flux3}, and Seedance 2.5~\cite{seedance25}), image diffusion models Qwen-Image 2.1~\cite{qwenimg21} and MiniMax H3 Image~\cite{h3image}, and hybrid pipelines coupling code or physical priors with video diffusion: VideoCoCo~\cite{li2026videococo}, Coda-DaVinci~\cite{ji2026codadavinci}, Video-Coder-9B~\cite{wang2026videocoder}, and VideoPhysEdit~\cite{yue2026videophysedit}.

\paragraph{Controlled baselines.}
Across all four physical video benchmarks, our controlled pipelines hold GPT-6.2-Sol, the isolated workspace, and the model-call budget fixed while replacing Python pixel synthesis with Blender 4.5.
\emph{Blender} outputs the rendered 3D animation directly, whereas \emph{Blender + MiniMax H3} takes this 3D animation and applies the MiniMax H3 Turbo LoRA~\cite{minimaxh3}.

\paragraph{Evaluation protocol.}
\looseness=-1 Official evaluators score Physics-IQ, World Models' Last Exam, GPT-4o-based~\cite{gpt4ojudge} PhyGenBench, PCVE, RoboJudge, and OmniPhys, with published baseline scores underlined where available.
All compared methods on RBench and PhyEditBench are judged uniformly with GPT-6.1-Sol~\cite{oai61sol}, and \mbox{WorldArena2} averages the 11 of 15 metrics computable without the unreleased ground-truth videos.
By default, PixelWorld runs at High reasoning effort at 720p and 24\,FPS and scores the final output of the first session passing format validation within up to five attempts per video or one attempt per image, with up to 1M output tokens per attempt; generation failures are scored as 0, while official benchmarks average over evaluator-scored items. Full implementation, baseline, and evaluation details are provided in the Appendix.

\section{Applications and Main Results}
\label{sec:experiments}

\subsection{Physical Video Generation and Editing}
\label{sec:video-results}


With GPT-6.3-Astra, PixelWorld achieves the top score across all four physical video benchmarks in Table~\ref{tab:main}, tying Gemini~4 Hydrogen (hereafter Gemini Hydrogen) on PhyGenBench and outperforming all standalone video generators and hybrid baselines. On image-conditioned physical continuation, four PixelWorld backbones surpass every published video generator on Physics-IQ, and five backbones, including Qwen4 Max, surpass all reported diffusion and hybrid baselines on World Models' Last Exam. Even without reference images on PhyGenBench, all 14 evaluated LLMs under pixel programming outperform every standalone video diffusion and prior hybrid baseline in overall score, showing that strong physical consistency under pixel programming does not depend on reusing observed pixels.

Counterfactual physical video editing on PCVE, where models must propagate altered physical attributes such as mass or friction in a source video, reveals an even sharper gap between the two paradigms. Every standalone video generator scores below zero, whereas pixel programming achieves positive Physical Editing Scores across all 14 evaluated LLMs.

In controlled comparisons with GPT-6.2-Sol, pixel programming consistently outperforms both Blender and the Blender-guided diffusion hybrid across all four benchmarks, with downstream diffusion modestly improving Blender's forward-generation scores while degrading counterfactual editing on PCVE.

\begin{table}[t!]
\centering
\begin{minipage}[b]{0.50\linewidth}
\vspace{0pt}
\centering
\renewcommand{\arraystretch}{1.25}
\setlength{\tabcolsep}{3.8pt}
{\footnotesize%
\begin{tabular}{lccc}
\textbf{Method} & \textbf{RBench}$^{\dagger}\!{\uparrow}$ & \textbf{RoboJudge}${\uparrow}$ & \shortstack{\textbf{WorldArena2}$^{\ddagger}\!{\uparrow}$} \\
\shline
\multicolumn{4}{@{}l}{\textit{Video generation baselines}} \\
MiniMax H3\modelcite{minimaxh3} & 0.325 & \reported{3.716} & 69.68 \\
Cosmos 3 Super\modelcite{cosmos3super} & 0.254 & \reported{3.497} & 59.86 \\
Wan 2.2 TI2V-5B\modelcite{wan22} & 0.067 & \reported{2.584} & 51.96 \\
\midrule
\multicolumn{4}{@{}l}{\textit{PixelWorld (pixel programming)}} \\
\rowcolor{Gray} GPT-6.3-Astra\modelcite{oai63astra} & \best{0.439} & \best{4.110} & \best{69.92} \\
\rowcolor{Gray} GPT-6.2-Sol\modelcite{oai62as} & 0.283 & 3.840 & 67.06 \\
\end{tabular}}

\caption{\textbf{Embodied video generation.} Bold marks the best score; \mbox{underlined} scores are from prior evaluations. $^{\dagger}$GPT-6.1-Sol judges RBench. $^{\ddagger}$Local 11-of-15 \mbox{WorldArena2} average without ground-truth videos.}
\label{tab:embodied-main}
\end{minipage}\hfill
\begin{minipage}[b]{0.46\linewidth}
\vspace{0pt}
\centering
\renewcommand{\arraystretch}{1.18}
\setlength{\tabcolsep}{6.5pt}
{\footnotesize%
\begin{tabular}{lcc}
\textbf{Method} & \textbf{OmniPhys}${\uparrow}$ & \textbf{PhyEditBench}$^{\dagger}\!{\uparrow}$ \\
\shline
\multicolumn{3}{l}{\textit{Image diffusion models}} \\
Qwen-Image 2.1\modelcite{qwenimg21} & 0.212 & 6.44 \\
MiniMax H3 Image\modelcite{h3image} & 0.438 & 7.60 \\
\midrule
\multicolumn{3}{l}{\textit{PixelWorld (pixel programming)}} \\
\rowcolor{Gray} GPT-6.3-Astra\modelcite{oai63astra} & \best{0.526} & \best{8.25} \\
\rowcolor{Gray} GPT-6.2-Astra\modelcite{oai62as} & 0.511 & 8.03 \\
\rowcolor{Gray} Claude Opus 5.5\modelcite{opus55} & 0.478 & 7.73 \\
\rowcolor{Gray} Gemini Hydrogen\modelcite{gemini4hydrogen} & 0.474 & 7.77 \\
\rowcolor{Gray} GPT-6.1-Sol\modelcite{oai61sol} & 0.471 & 7.76 \\
\rowcolor{Gray} GPT-6.2-Sol\modelcite{oai62as} & 0.464 & 7.99 \\
\rowcolor{Gray} DeepSeek-V4.1-Flash\modelcite{dsv41flash} & 0.394 & 6.45 \\
\end{tabular}}

\caption{\textbf{Physical image generation and editing.} Bold marks the best score. $^{\dagger}$GPT-6.1-Sol judges PhyEditBench.}
\label{tab:phyedit-main}\label{tab:omniphys-main}
\end{minipage}
\vspace{-1.5mm}
\end{table}

\subsection{Embodied Video Generation}
\label{sec:embodied-simulation}

Robotic manipulation requires persistent physical contact, which video diffusion models often fail to maintain, causing grasped objects to drift or slip through the gripper. Pixel programming addresses this by letting the LLM explicitly encode rigid grasp transformations and depth-aware finger compositing (Figure~\ref{fig:pipeline}). Across the action-conditioned robotic benchmarks in Table~\ref{tab:embodied-main}, GPT-6.3-Astra outperforms MiniMax H3 on RBench and RoboJudge and edges it out on WorldArena2. These gains scale with the underlying LLM backbone, as GPT-6.2-Sol surpasses MiniMax H3 on RoboJudge while trailing it on RBench and WorldArena2.

\subsection{Physical Image Generation and Editing}
\label{sec:image-results}
\looseness=-1 Across text-to-image physical reasoning on OmniPhys and physically grounded image editing on PhyEditBench (Table~\ref{tab:omniphys-main}), six of seven LLMs surpass MiniMax H3 Image by explicitly coding geometry, optics, and localized edit masks.

\section{Analyses, Ablations, and Discussion}
\label{sec:appearance}\label{sec:unconditioned-analysis}\label{sec:ablations}

Having established the main benchmark results, we now examine how pixel programming models physics, how its test-time compute and capabilities scale, and where its current boundaries lie.

\subsection{How Do LLMs Model Physics in Pixel Programming?}
\label{sec:program-behavior}

\begin{figure}[!t]
\centering
\includegraphics[width=0.98\linewidth]{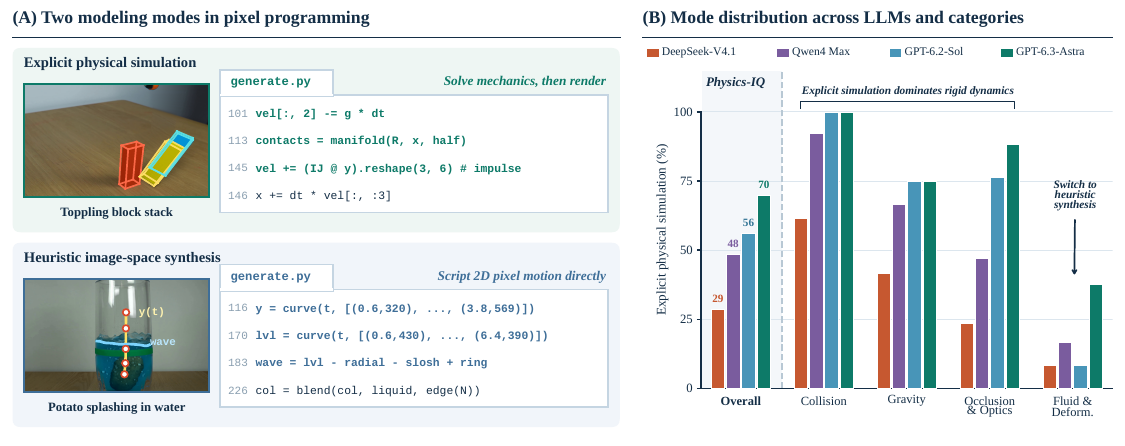}
\caption{\textbf{Physics-modeling modes in pixel programming.} \textbf{A:}~Explicit physical simulation versus heuristic image-space synthesis. \textbf{B:}~Distribution of explicit simulation across physical categories and LLM backbones on Physics-IQ.}
\label{fig:model-behavior}
\end{figure}

Rather than prescribing a fixed modeling workflow, PixelWorld leaves the LLM free to formulate scene dynamics and synthesize RGB frames for each task. While Figure~\ref{fig:pipeline} presents one illustrative case on robotic grasping, a broader analysis across Physics-IQ reveals two primary physics-modeling modes, summarized in Figure~\ref{fig:model-behavior}A. In \emph{explicit physical simulation}, the program formulates and integrates physical laws before rendering pixels. For instance, to animate a toppling block stack, it computes gravitational acceleration and resolves 3D contact impulses prior to image projection. In \emph{heuristic image-space synthesis}, the program bypasses governing equations and directly parameterizes 2D trajectories, masks, and wave patterns in pixel space, as in a potato splashing into water.

\FloatBarrier

Figure~\ref{fig:model-behavior}B shows the distribution of these two modes across four LLM backbones and four physical categories. Stronger backbones use explicit physical simulation far more frequently overall, whereas weaker models often resort to coarse 2D keyframe interpolation even for rigid objects. Yet frontier LLMs do not apply explicit simulation uniformly across regimes: they predominantly use explicit mechanics for collisions, gravity, and occlusion, while shifting to heuristic image-space synthesis for fluids and deformable objects, where coding an accurate continuum solver from scratch in Python is substantially more demanding than rigid-body integration.
\FloatBarrier

\begin{tcolorbox}[myquote]
Without a prescribed workflow, stronger LLMs adapt how they model physics to the scene regime, using explicit mechanics for rigid-body dynamics and heuristic image-space synthesis for fluids and deformable objects.
\end{tcolorbox}

\subsection{What Physical Information Do Generated Programs Expose?}
\label{sec:program-probe}

Unlike neural video generators, which represent dynamics implicitly in network weights and latent states, PixelWorld expresses scene evolution explicitly as executable Python code. This programmatic representation raises a natural question: what physical information is encoded in the generated code, and does it make world modeling interpretable and auditable? Below, we examine this question from two complementary angles: whether physical processes can be recovered directly from code without rendering, and whether physical failures can be traced to their source in code.

\begin{figure}[!t]
\centering
\includegraphics[width=0.98\linewidth]{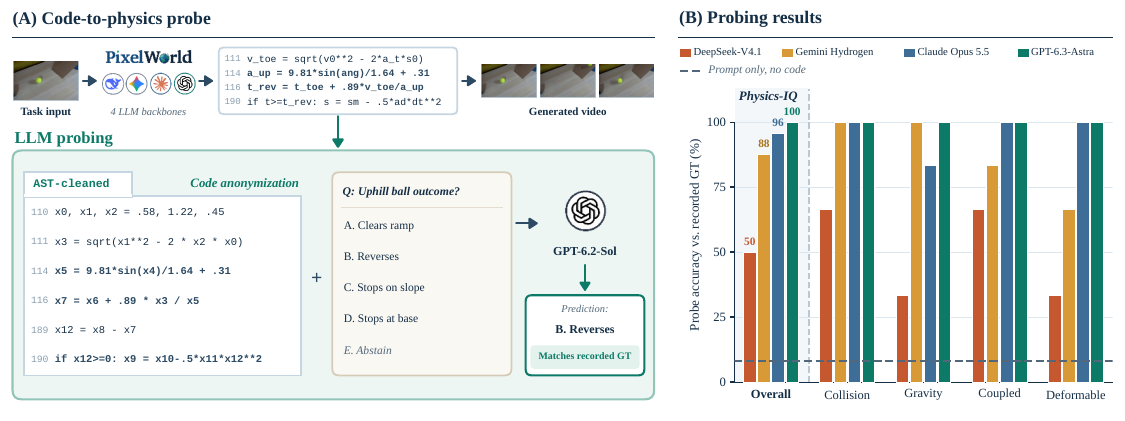}
\caption{\textbf{Recovering physical processes from code.} \textbf{A:}~Blind probing from AST-anonymized programs without visual input using a GPT-6.2-Sol judge. \textbf{B:}~Qualitative outcome recovery across $n=24$ stratified Physics-IQ scenes relative to the overall prompt-only baseline (dashed line).}
\label{fig:program-physics-probe}
\end{figure}

\paragraph{Recoverable physical process.}
We first test whether a scene's qualitative physical process, such as whether an uphill-rolling ball clears a ramp or reverses direction, is encoded directly in the generated program rather than emerging only in rendered frames. To rule out lexical shortcuts from comments or descriptive variable names, we design a blind code-to-physics probe. As shown in Figure~\ref{fig:program-physics-probe}A, we strip all comments and string literals from each program and anonymize user-defined identifiers at the AST level. A judge LLM then predicts the resulting physical outcome solely from the anonymized code, without access to either the input image or the rendered video frames.

As shown in Figure~\ref{fig:program-physics-probe}B, the text prompt alone provides minimal predictive signal because decisive geometric cues reside in the initial image. From the anonymized programs, by contrast, qualitative outcome recovery against recorded real-world events rises steadily across model tiers from DeepSeek-V4.1-Flash (hereafter DeepSeek-V4.1) and Gemini Hydrogen to Claude Opus~5.5 and GPT-6.3-Astra, closely matching unanonymized code. These results indicate that generated programs encode physical processes directly in their numerical state updates and control flow.
\FloatBarrier

\begin{figure}[!t]
\centering
\includegraphics[width=0.98\linewidth]{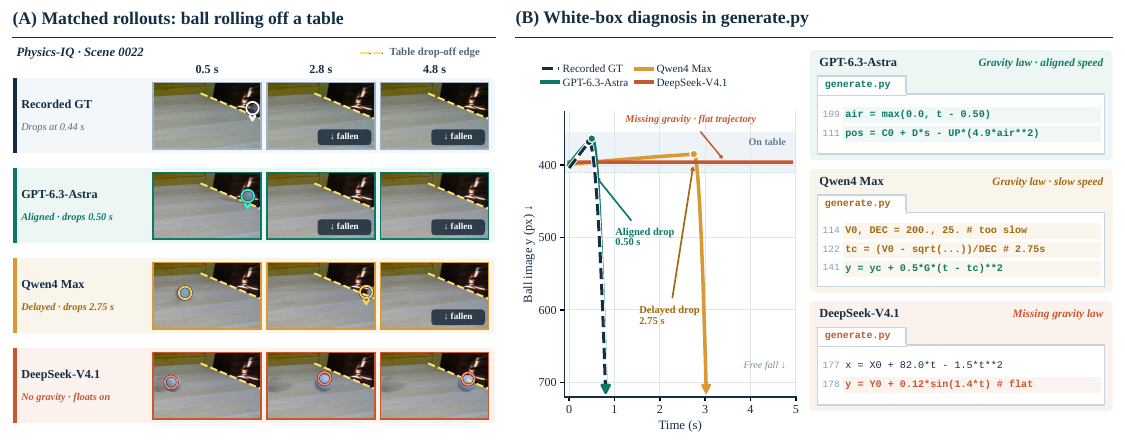}
\caption{\textbf{Disentangling failure modes through generated code.} \textbf{A:}~Rollouts of a ball leaving a tabletop against the recorded ground truth. \textbf{B:}~Tracked vertical trajectories and state updates separating speed misestimation from missing gravity.}
\label{fig:program-error-trace}
\end{figure}

\paragraph{Traceable failure modes.}
Beyond recovering predicted processes, reading the generated code directly reveals how errors arise when pixel programming produces inaccurate physics. Whereas black-box video metrics reduce trajectory deviations to a single aggregate score, code inspection separates structural errors that omit a governing physical law from calibration errors that apply an appropriate law with misestimated scene parameters.

Figure~\ref{fig:program-error-trace} visualizes a representative example of a ball rolling off a table. GPT-6.3-Astra models both horizontal rolling and gravitational free fall with a calibrated rolling speed that matches the recorded drop-off timing, whereas weaker models fail for distinct, code-visible reasons. Qwen4 Max models vertical free fall under constant gravitational acceleration but underestimates the initial rolling speed from the single input image, delaying the drop-off. DeepSeek-V4.1 instead omits gravitational acceleration from its vertical update, leaving the ball gliding horizontally past the table edge. Across rigid-body scenes, program audits further show that stronger LLMs largely eliminate missing-law errors, leaving single-frame parameter estimation as the primary remaining bottleneck (Appendix~\ref{app:trace-analysis}).
\FloatBarrier

\begin{tcolorbox}[myquote]
Executable pixel programs make world modeling interpretable and auditable by exposing simulated physical processes in numerical logic and making failure modes directly traceable in code.
\end{tcolorbox}

\subsection{Why Does Pixel Programming Outperform 3D and Diffusion Pipelines?}
\label{sec:pipeline-analysis}

\begin{figure}[!t]
\centering
\includegraphics[width=0.98\linewidth]{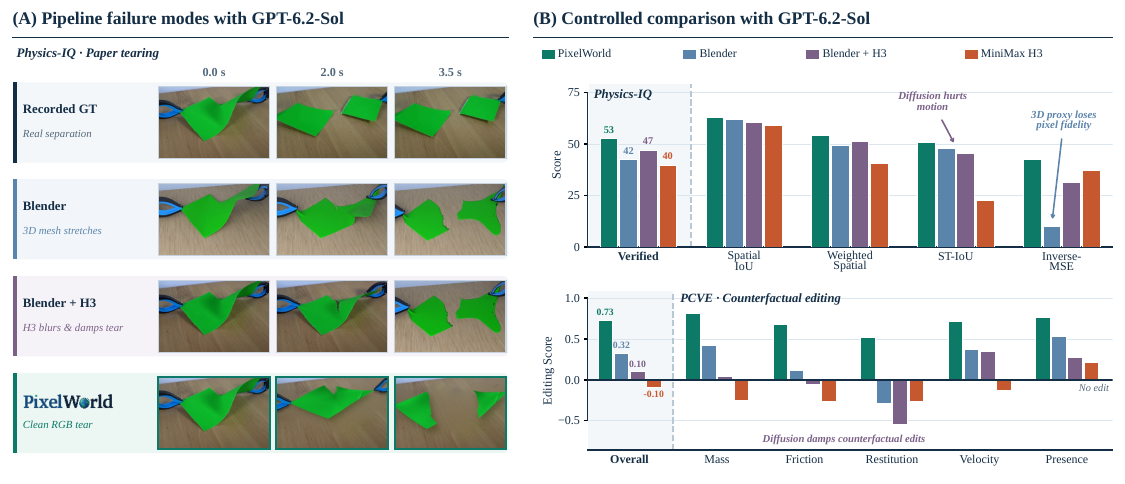}
\caption{\textbf{Controlled pipeline comparison with GPT-6.2-Sol.} \textbf{A:}~Proxy distortion and diffusion damping on paper tearing. \textbf{B:}~Performance across Physics-IQ submetrics (top; 3D pipelines omit the frame-0 gate) and PCVE edited attributes (bottom) with Blender~4.5 and MiniMax H3 Turbo.}
\label{fig:temporal-rollout}
\end{figure}

To understand why pixel programming outperforms Blender and Blender-guided diffusion in controlled comparisons with GPT-6.2-Sol, Figure~\ref{fig:temporal-rollout} examines their behavior qualitatively and across benchmark submetrics.

Figure~\ref{fig:temporal-rollout}A visualizes a representative paper-tearing scene. Reconstructing the photographed sheet with proxy 3D meshes in Blender distorts both surface appearance and material mechanics, causing the sheet to stretch rather than tear cleanly. Passing this 3D animation through downstream video diffusion softens the synthetic appearance, yet blurs the tear boundary and damps physical separation. Operating directly on the observed RGB image allows PixelWorld to preserve the real surface texture and separate the two torn paper halves cleanly over time.

As shown in Figure~\ref{fig:temporal-rollout}B, both 3D proxy distortion and diffusion prior damping extend across benchmarks. On Physics-IQ, 3D proxy reconstruction markedly reduces pixel-level fidelity on Inverse-MSE, while downstream diffusion partially recovers appearance at the expense of spatiotemporal motion accuracy. On PCVE counterfactual editing, where models must simulate altered attributes such as mass, friction, or restitution, downstream diffusion consistently lowers editing accuracy relative to Blender alone, consistent with the pretrained video prior pulling unusual counterfactual trajectories back toward typical motion. In these controlled pipelines, direct RGB execution avoids both bottlenecks.
\FloatBarrier

\begin{tcolorbox}[myquote]
Computing dynamics directly over observed RGB pixels avoids 3D proxy distortion and diffusion prior damping, preserving both surface appearance and prescribed counterfactual motion.
\end{tcolorbox}

\subsection{Can LLMs Perform Pixel Programming Without Vision?}
\label{sec:visual-access-ablation}

Pixel programming shows that an LLM can generate physical dynamics directly in pixel space through code. This symmetry raises a natural question: can an LLM also perceive the observed input scene directly in that same pixel space through executable Python code, without relying on any pretrained vision encoder?

\begin{figure}[!t]
\centering
\includegraphics[width=0.98\linewidth]{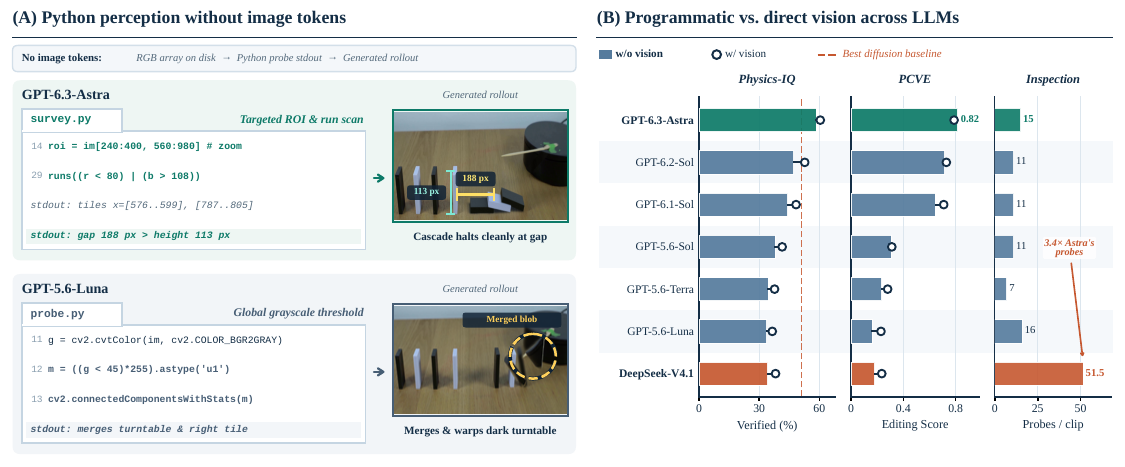}
\caption{\textbf{Programmatic perception without visual tokens.} \textbf{A:}~Targeted contact-region measurement versus coarse global thresholding. \textbf{B:}~Performance with and without visual tokens on Physics-IQ and PCVE alongside pre-render Python probing volume.}
\label{fig:visual-access-mechanism}
\end{figure}

\begin{figure}[!t]
\centering
\vspace{-2mm}
\includegraphics[width=0.98\linewidth]{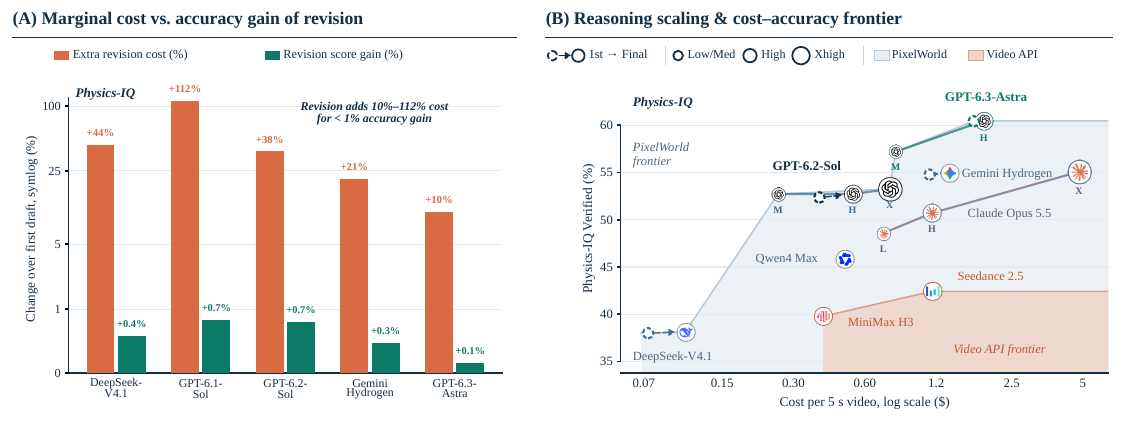}
\vspace{-1.5mm}
\caption{\textbf{Test-time compute allocation and cost--accuracy scaling on Physics-IQ.} \textbf{A:}~Relative API cost increase versus relative score gain from post-draft revision (symlog scale). \textbf{B:}~Cost--accuracy frontier across selected configurations and commercial video APIs.}
\label{fig:cost}
\vspace{-1.5mm}
\end{figure}

To test this, we withhold all visual tokens from the LLM so that no vision-encoder features enter the model, leaving input images and videos accessible only as raw NumPy RGB arrays on disk. As shown in Figure~\ref{fig:visual-access-mechanism}B, GPT-6.3-Astra retains strong physical accuracy under purely programmatic perception: it still outperforms all standalone video diffusion baselines on Physics-IQ and slightly improves over its vision-enabled counterpart on PCVE by numerically tracking object centroids across source frames. Weaker backbones, by contrast, show marked losses on single-frame inputs.

\looseness=-1 We further investigate how blinded LLMs inspect scenes through code in Figure~\ref{fig:visual-access-mechanism}A. On a domino scene, GPT-6.3-Astra writes targeted Python measurement scripts that crop the domino row, compute the pixel gap relative to tile height, and infer that the toppling cascade halts at the gap. A weaker model instead applies a coarse global grayscale threshold across the full frame, merging the dark turntable with an adjacent tile and corrupting the subsequent rollout. Comparing inspection volume in Figure~\ref{fig:visual-access-mechanism}B confirms that pre-render probing count alone does not explain accuracy: several weaker models run fewer probes than GPT-6.3-Astra whereas DeepSeek-V4.1 runs over three times as many yet still drops sharply, indicating that programmatic perception depends on targeted geometric measurement rather than probing volume.
\FloatBarrier

\begin{tcolorbox}[myquote]
Even without a pretrained vision encoder, frontier LLMs can write Python code to perceive scene geometry from raw pixels and simulate physical dynamics directly in pixel space.
\end{tcolorbox}

\begin{figure}[!t]
\centering
\includegraphics[width=0.98\linewidth]{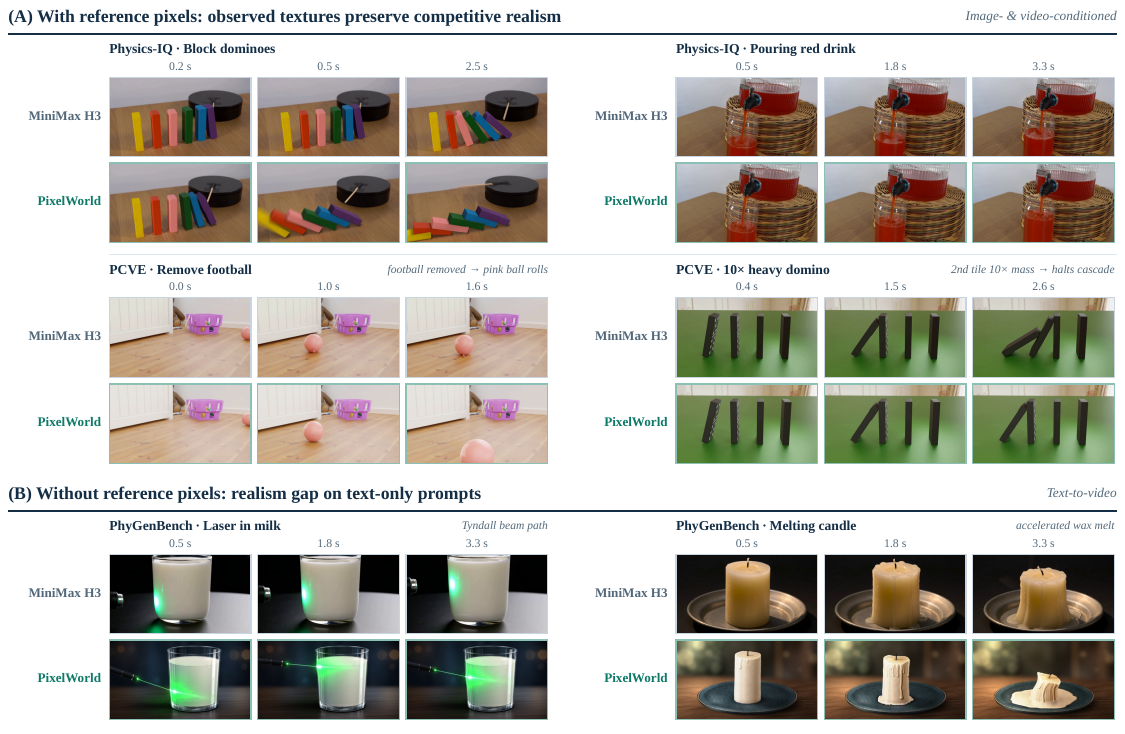}
\vspace{-0.5mm}
\caption{\textbf{Visual realism with and without reference pixels.} Temporal comparisons between 50-step MiniMax H3 and PixelWorld (GPT-6.3-Astra) across \textbf{A:}~image- and video-conditioned scenes and \textbf{B:}~text-only generation prompts.}
\label{fig:task_exp}
\end{figure}

\subsection{How Do Test-Time Compute and Cost Scale?}
\label{sec:cost}

Whereas video diffusion models scale test-time compute through iterative denoising steps, PixelWorld operates as an agentic draft-and-revise framework: the LLM reasons upfront to write an initial program and can subsequently inspect rendered frames to revise it. Below, we examine whether post-draft visual revision improves physical accuracy and how overall per-video API generation cost scales across reasoning regimes.

\paragraph{Limited gains from post-draft revision.}
\looseness=-1 Offline rescoring of the first valid draft against the final post-revision submission within each accepted session in Figure~\ref{fig:cost}A shows that physical accuracy is largely established in the initial draft: subsequent visual self-revision adds substantial API cost across backbones while yielding only marginal aggregate improvement. Without ground-truth future frames at test time, inspecting rendered drafts repairs obvious compositing seams in some scenes yet perturbs plausible motion timing in others. Because our default protocol runs the agent loop without early stopping, this finding leaves clear headroom for improving generation efficiency by halting after the first valid draft.

\paragraph{Reasoning effort and Pareto frontier.}
\looseness=-1 We next analyze upfront reasoning effort alongside per-video API cost in Figure~\ref{fig:cost}B. Unlike post-draft revision, scaling upfront reasoning from the lowest tested tier to High improves physical accuracy on seven of eight evaluated backbones while remaining flat on GPT-6.2-Sol, with model-dependent returns beyond High. Together with first-draft stopping, varying backbone capability and reasoning effort traces a clear cost--accuracy Pareto frontier that outperforms commercial video APIs across operating regimes: lightweight configurations surpass MiniMax H3 and Seedance~2.5 at lower per-video cost, while higher-reasoning frontier LLM backbones trade additional upfront test-time compute for peak physical video consistency.

\begin{tcolorbox}[myquote]
Physical accuracy in PixelWorld is largely determined by the first draft rather than post-draft revision, leaving headroom for greater efficiency through early stopping. Scaling upfront reasoning traces a cost--accuracy Pareto frontier ranging from lower cost than commercial video APIs to frontier physical accuracy.
\end{tcolorbox}

\subsection{How Visually Realistic Are the Generated Videos?}
\label{sec:realism-analysis}

\begin{figure}[!t]
\centering
\includegraphics[width=0.98\linewidth]{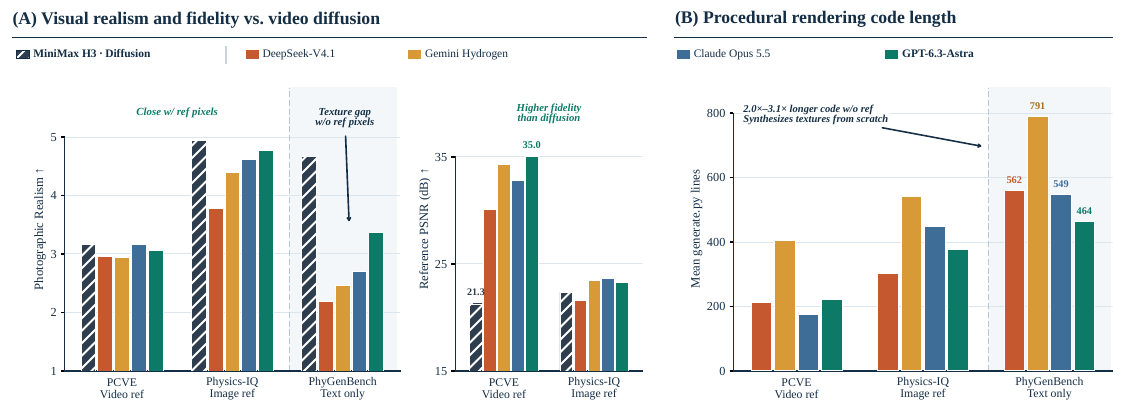}
\vspace{-1mm}
\caption{\textbf{Visual quality versus procedural rendering code length.} \textbf{A:}~Judged photographic realism and reference PSNR relative to MiniMax H3. \textbf{B:}~Mean \texttt{generate.py} length across video-conditioned, image-conditioned, and text-only settings.}
\label{fig:visual-quality}
\end{figure}

Because our primary benchmarks mainly evaluate physical consistency and task execution, we next examine the pure visual quality of pixel programming compared with video diffusion. We evaluate video-conditioned PCVE, image-conditioned Physics-IQ, and text-only PhyGenBench against MiniMax H3 through qualitative sequences in Figure~\ref{fig:task_exp} and quantitative comparisons of judged photographic realism~\cite{oai61sol} and paired-target PSNR~\cite{hore2010psnr} in Figure~\ref{fig:visual-quality}A.

As shown in Figures~\ref{fig:task_exp}A and~\ref{fig:visual-quality}A, visual quality is competitive when reference pixels are available. On PCVE and Physics-IQ, generated programs segment and transform real object textures from the input while inpainting newly exposed background strips, as illustrated by domino toppling and counterfactual football removal, enabling GPT-6.3-Astra to surpass MiniMax H3 in reference-based fidelity while closely approaching its perceptual realism.

Without reference pixels on text-only PhyGenBench, however, visual realism falls noticeably behind video diffusion, even though the physical process remains clear in examples such as laser scattering in milk and a melting candle in Figure~\ref{fig:task_exp}B. Figure~\ref{fig:visual-quality}B reflects this added procedural rendering burden through the length of the generated \texttt{generate.py} scripts: across all four model families, program length rises steadily from video-conditioned PCVE to image-conditioned Physics-IQ and peaks sharply on text-only PhyGenBench, where a single Python script must synthesize scene geometry, lighting, dynamics, and surface textures entirely from procedural primitives. Blind pairwise evaluations confirm this trade-off (Appendix~\ref{app:blind-panel}), identifying open-ended texture synthesis from scratch as a key bottleneck of purely programmatic generation.

\begin{tcolorbox}[myquote]
With reference images or videos, pixel programming approaches video diffusion in visual realism by reusing observed textures, while procedural texture synthesis from scratch remains a bottleneck in text-only generation.
\end{tcolorbox}

\subsection{How Does Pixel Programming Scale with General LLM Capabilities?}
\label{sec:capability-scaling}

That off-the-shelf LLMs can generate physically consistent videos directly in pixels without task-specific training is striking, as writing a valid pixel program requires combining several distinct abilities within a single loop. We therefore examine how pixel-programming performance correlates and scales with core capabilities of general-purpose LLMs.

\begin{figure}[!t]
\centering
\includegraphics[width=0.95\linewidth]{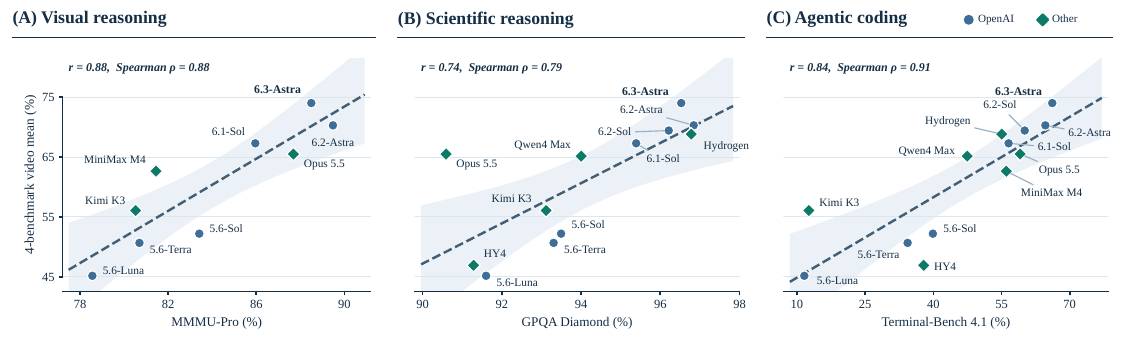}
\caption{\textbf{Scaling with general LLM capabilities.} Mean physical video score versus external benchmarks across backbones with published scores for \textbf{A:}~multimodal reasoning ($n=9$), \textbf{B:}~scientific reasoning ($n=12$), and \textbf{C:}~agentic coding ($n=13$).}
\label{fig:capability-correlations}
\end{figure}

In Figure~\ref{fig:capability-correlations}, we compare each backbone's average score across our four physical video benchmarks with external evaluations of multimodal visual reasoning on MMMU-Pro~\cite{yue2025mmmupro}, scientific reasoning on GPQA Diamond~\cite{rein2024gpqa}, and agentic coding on Terminal-Bench~4.1~\cite{merrill2026terminalbench}. Across all three panels, physical video performance scales positively with each capability dimension. This joint scaling reflects the composite structure of pixel programming: extracting spatial geometry from visual inputs draws on multimodal perception, formulating governing dynamics draws on scientific reasoning, and implementing reliable rendering routines draws on agentic coding. Across evaluated model tiers, physical world modeling in pixel space thus improves alongside general foundation model capabilities, without task-specific training.

\begin{tcolorbox}[myquote]
Pixel programming draws jointly on multimodal perception, scientific reasoning, and agentic coding, scaling consistently alongside general-purpose foundation model capabilities.
\end{tcolorbox}

\section{Concluding Remarks}
\label{sec:conclusion}

This work investigates a simple question: whether general-purpose LLMs can simulate the physical world by directly manipulating pixels. Through \textbf{PixelWorld}, we show that \emph{pixel programming}, in which an LLM writes and executes Python code to compute scene dynamics and output raw RGB frames directly, unifies physical video generation and editing, embodied video generation, and image generation and editing without external physics engines, 3D renderers, diffusion models, or task-specific training. With GPT-6.3-Astra, this simple paradigm outperforms all compared diffusion and hybrid baselines on primary metrics across nine benchmarks, while evaluations of 14 LLMs on physical video tasks demonstrate broad gains over standalone video generators, consistent advantages over Blender and Blender-guided diffusion in controlled comparisons with GPT-6.2-Sol, and close scaling across model capability tiers alongside external evaluations of multimodal perception, scientific reasoning, and agentic coding.

More broadly, our findings suggest that executable code and neural generative priors offer distinct inductive biases for world modeling. Expressing scene evolution directly as Python computation over RGB arrays unifies programmatic perception and physical simulation in the same pixel space even without a vision encoder, adapts flexibly across physical regimes, establishes most of its physical accuracy on the first draft at competitive cost, and renders both physical processes and failure modes interpretable and auditable. At the same time, physical structure and natural visual appearance place different demands on generation. Explicit programs capture governing laws, persistent contact, and counterfactual dynamics cleanly while preserving realism when observed textures can be reused, whereas synthesizing high-frequency natural textures from scratch without reference pixels demands substantial procedural rendering code. Single-frame parameter ambiguity also bounds forward prediction, while moving cameras, large disocclusions, and execution latency remain open challenges.

These complementary strengths point to several promising directions, including coupling programmatic physical structure with learned visual priors without sacrificing physical fidelity, developing interactive world programs that generalize across counterfactual parameter and viewpoint edits, and accelerating execution for closed-loop embodied control. We hope that the simplicity, interpretability, and scalability of pixel programming will encourage broader exploration of physical world modeling and visual generation with LLMs directly in pixel space.

\newpage

\pdfbookmark[1]{References}{references}
\bibliographystyle{plainnat}
\bibliography{references}

\clearpage
\newpage
\appendix
\onecolumn
\renewcommand{\thepart}{}
\renewcommand{\partname}{}
\part{\texorpdfstring{\centering\sphereheadingfont\fontsize{17}{14}\selectfont
   \color{sphereaccent}Appendix}{Appendix}}
\parttoc
\newpage

\section{Experimental Setup Details}
\label{app:protocol}

\subsection{Benchmark Input and Output Specifications}
Table~\ref{tab:contracts} summarizes the task contracts across all nine benchmarks. Under \emph{w/ vision}, task-provided visual inputs and rendered previews are passed to the LLM's multimodal encoder; under \emph{w/o vision}, $\textsc{Inspect}$ is disabled so the LLM receives text only, while Python scripts retain identical local disk access to permitted inputs. On Physics-IQ and World Models' Last Exam, the submission validator additionally verifies that frame~0 matches the input image exactly.

\begin{table}[!ht]
\centering
\footnotesize
\tablestyle{4pt}
\begin{tabularx}{\linewidth}{lYccl}
\textbf{Benchmark} & \textbf{Cases} & \textbf{Output size} & \textbf{FPS / frames} & \textbf{Permitted input}\\
\shline
Physics-IQ Verified & 198 & $1280\times720$ & 24 / 120 & Prompt and first image\\
World Models' Last Exam & 40 & Height 720 & 24 / 120 & Prompt and first image\\
PhyGenBench & 160 & $1280\times720$ & 24 / 120 & Prompt only\\
PCVE-RigidBench & 129 & $1280\times720$ & 24 / 96 & Prompt and source video\\
RBench Common Manipulation & 50 & Short edge 720 & 24 / 120 & Prompt and first image\\
RoboJudge shared-50 & 50 & Short edge 720 & 24 / 120 & Prompt and first image\\
WorldArena 2.0 Track~1 & 1000 & $640\times480$ & 24 / $\leq\min(121,T_{\mathrm{GT}})$ & Prompt and first image\\
OmniPhys & 274 & $1024\times1024$ & \deemph{--} & Prompt only\\
PhyEditBench TypeE & 238 & Native source size & \deemph{--} & Prompt and source image\\
\end{tabularx}
\caption{\textbf{Input permissions and output specifications across all nine benchmarks.}}
\label{tab:contracts}
\end{table}

\subsection{Baseline Implementation and API Cost Accounting}
\label{app:minimax-pe}\label{app:rendering-refs}\label{app:hybrid-inputs}\label{app:api-cost}\label{app:main-video-usage}
For local evaluations on RBench, WorldArena2, visual quality, and blind pairwise comparisons, we run MiniMax H3 for 50 non-distilled denoising steps with official prompt-enhancement templates applied by GPT-6.1-Sol; RoboJudge uses the benchmark-provided five-seed MiniMax H3 aggregate. In controlled pipeline comparisons under fixed GPT-6.2-Sol, \emph{Blender} executes agent-written Blender~4.5 Python scripts directly, and \emph{Blender + MiniMax H3} passes the rendered 3D animation through the MiniMax H3 Turbo LoRA~\cite{minimaxh3} under the same workspace and call budget.

For API request $q$ in an accepted session with total input tokens $I_q$, cache-read tokens $C_q$, cache-write tokens $W_q$, and output tokens $O_q$ (including reasoning tokens), per-video cost under published Standard API rates $(p_i, p_c, p_w, p_o)$ in Table~\ref{tab:api-rates} is
\begin{equation}
C = 10^{-6}\sum_q \big[(I_q - C_q - W_q)p_i + C_q p_c + W_q p_w + O_q p_o\big],
\end{equation}
compared in Figure~\ref{fig:cost}B against commercial list prices per 5\,s clip (\$0.40 for MiniMax H3~\cite{minimax2026videopricing}; \$1.156 for Seedance~2.5~\cite{byteplus2026videopricing}). Table~\ref{tab:token-cache-usage} reports mean per-video token volume and prefix cache-hit rates ($\sum_q C_q / \sum_q I_q$).

\begin{table}[!ht]
\centering
\footnotesize\tablestyle{4pt}
\begin{tabularx}{\linewidth}{lYYYY}
\textbf{Model} & \textbf{Input} & \textbf{Cache read} & \textbf{Cache write} & \textbf{Output} \\
\shline
GPT-6.3-Astra / GPT-6.2-Astra\modelcite{oai63astra,oai62as} & 8.00 & 0.40 & 10.00 & 40.00 \\
GPT-6.2-Sol / GPT-6.1-Sol\modelcite{oai62as,oai61sol} & 2.00 & 0.10 & 2.50 & 10.00 \\
GPT-5.6-Sol\modelcite{oai56} & 5.00 & 0.50 & 6.25 & 30.00 \\
GPT-5.6-Terra\modelcite{oai56} & 2.00 & 0.20 & 2.50 & 12.00 \\
GPT-5.6-Luna\modelcite{oai56} & 0.20 & 0.02 & 0.25 & 1.20 \\
Claude Opus 5.5\modelcite{opus55} & 4.00 & 0.20 & 8.00 & 20.00 \\
Gemini Hydrogen\modelcite{gemini4hydrogen} & 1.50 & 0.075 & \deemph{--} & 7.50 \\
Qwen4 Max\modelcite{qwen4max} & 1.50 & 0.075 & \deemph{--} & 4.50 \\
Kimi K3\modelcite{kimik3} & 3.00 & 0.30 & \deemph{--} & 15.00 \\
Hunyuan HY4\modelcite{tencenthy4} & 0.834 & 0.042 & \deemph{--} & 2.501 \\
MiniMax M4\modelcite{minimaxm4} & 0.80 & 0.05 & \deemph{--} & 3.10 \\
DeepSeek-V4.1-Flash\modelcite{dsv41flash} & 0.30 & 0.006 & 0.30 & 1.20 \\
\end{tabularx}
\caption{\textbf{Published Standard API token rates} (USD per $10^6$ tokens).}
\label{tab:api-rates}
\end{table}

\begin{table}[!t]
\centering
{\footnotesize\tablestyle{2.1pt}%
\begin{tabularx}{\linewidth}{lYYYYYYYYYYYY}
& \multicolumn{4}{c}{\textbf{Physics-IQ} (I2V)} & \multicolumn{4}{c}{\textbf{PhyGenBench} (T2V)} & \multicolumn{4}{c}{\textbf{PCVE} (V2V)} \\
\textbf{Model} & \textbf{In\,(M)} & \textbf{Out\,(K)} & \textbf{Cache} & \textbf{\$/vid} & \textbf{In\,(M)} & \textbf{Out\,(K)} & \textbf{Cache} & \textbf{\$/vid} & \textbf{In\,(M)} & \textbf{Out\,(K)} & \textbf{Cache} & \textbf{\$/vid} \\
\shline
GPT-6.3-Astra & 2.21 & 15.8 & 97.7\% & 1.91 & 1.38 & 15.0 & 97.4\% & 1.42 & 2.03 & 12.7 & 96.6\% & 1.84 \\
Gemini Hydrogen & 4.10 & 98.6 & 94.6\% & 1.36 & 1.21 & 54.5 & 90.2\% & 0.67 & 7.53 & 124.7 & 96.1\% & 1.93 \\
GPT-6.2-Astra & 0.86 & 10.5 & 96.7\% & 0.98 & 0.61 & 8.3 & 96.2\% & 0.76 & 1.12 & 9.5 & 96.4\% & 1.13 \\
GPT-6.2-Sol & 1.20 & 24.5 & 92.6\% & 0.53 & 0.53 & 18.4 & 90.7\% & 0.33 & 2.00 & 23.5 & 94.6\% & 0.64 \\
Claude Opus 5.5 & 1.14 & 33.4 & 95.3\% & 1.15 & 0.92 & 44.0 & 93.6\% & 1.52 & 1.45 & 33.3 & 95.6\% & 1.46 \\
GPT-6.1-Sol & 0.57 & 18.9 & 6.8\% & 1.26 & 0.30 & 12.6 & 79.6\% & 0.28 & 1.18 & 25.0 & 88.2\% & 0.63 \\
Qwen4 Max & 2.36 & 46.0 & 96.8\% & 0.49 & 0.89 & 30.0 & 94.7\% & 0.27 & 3.31 & 49.3 & 97.2\% & 0.60 \\
MiniMax M4 & 7.47 & 103.7 & 96.5\% & 0.89 & 1.81 & 47.8 & 96.6\% & 0.29 & 10.35 & 115.9 & 96.5\% & 1.15 \\
Kimi K3 & 3.77 & 59.0 & 96.9\% & 2.33 & 0.46 & 17.8 & 88.1\% & 0.55 & 2.43 & 45.4 & 91.7\% & 1.95$^{\ddagger}$ \\
GPT-5.6-Sol & 0.51 & 14.8 & 76.4\% & 1.24 & 0.23 & 9.5 & 76.4\% & 0.64 & 1.18 & 16.6 & 91.3\% & 1.55 \\
DeepSeek-V4.1-Flash & 3.30 & 58.0 & 98.4\% & 0.11$^{\ddagger}$ & 1.94 & 44.4 & 97.7\% & 0.08 & 12.27 & 106.1 & 98.7\% & 0.25$^{\ddagger}$ \\
GPT-5.6-Terra & 0.13 & 9.5 & 86.2\% & 0.17 & 0.08 & 6.6 & 81.2\% & 0.12 & 0.85 & 15.3 & 91.2\% & 0.49 \\
GPT-5.6-Luna & 0.27 & 12.6 & 89.3\% & 0.03 & 0.13 & 8.6 & 85.1\% & 0.02 & 2.08 & 28.2 & 94.2\% & 0.10 \\
\end{tabularx}}

\caption{\textbf{Mean per-video token volume, prefix cache-hit rate, and Standard-API cost (USD).} Costs are averaged per video; $^{\ddagger}$mean over sessions with complete usage logs.}
\label{tab:token-cache-usage}
\end{table}

\FloatBarrier
\subsection{Example Agent Instructions}
\label{app:instructions}
Representative session and workspace prompts supplied on Physics-IQ are shown below; instruction templates for all nine benchmarks are included in our code release.

\smallskip
\noindent\textbf{Session turn prompt:}
\begin{tcolorbox}[myquote]
\begin{Verbatim}[breaklines,fontsize=\footnotesize,baselinestretch=1.06]
Generate the RGB video requested in `prompt.txt`, following `GENERATION_RULES.md`. `first_frame.png` is attached visually. Visual image tools are available. Choose your own approach. You must produce the required output artifacts before finishing.

Aim for high-quality output while considering efficiency.
\end{Verbatim}
\end{tcolorbox}

\noindent\textbf{Workspace task prompt and output contract:}
\begin{tcolorbox}[myquote]
\begin{Verbatim}[breaklines,fontsize=\footnotesize,baselinestretch=1.06]
Static locked-off single-shot with fixed frame throughout filmed with constant framerate in real-time. The scene shows a realistic scientific demonstration. The scene only contains the described setup and actions. Two pillows are on a table and two grabber tools are positioned above them. The grabber tools release the brown tennis ball and the orange block.
# PixelWorld generation contract v2

- Use only `first_frame.png`, `prompt.txt` and `task_spec.json`. Work inside this workspace. No network, other cases, reference continuations, masks, scores, memory, external AI models, learned weights, external simulation/rendering engines, or subagents.
- Generate 120 RGB frames at 1280x720, 24 fps, for 5 seconds. Frame 00 must be pixel-identical to `first_frame.png`.
- You must create `generate.py`, run it, and call `artifact_io.save(frames, case_dir)` at least once before finishing. Finish only after the required output artifacts exist. Keep `generate.py` runnable so it regenerates the submitted RGB video.
- Local Python/numpy/PIL, mathematical geometry, motion, lighting, copying and warping pixels are allowed.
- If you revise the video, save each revised candidate before continuing. Avoid repeated revision without a clear expected improvement; aim for high-quality output while considering efficiency.
\end{Verbatim}
\end{tcolorbox}

\clearpage
\section{Additional Benchmark Results}
\label{app:video-eval}
Unless noted otherwise, bold marks the best score in each column and underlined entries report published baseline results.

\subsection{Physical Video Generation and Editing}
\label{app:last-exam}
On \textbf{Physics-IQ Verified}~\cite{motamed2025physicsiq,radsch2026physicsiqverified}, all 198 test cases across 66 three-view scenes are scored at 24\,FPS by normalizing Spatial IoU, Weighted Spatial IoU, Spatiotemporal IoU, and Inverse-MSE against real-take variance on a 0--100 scale (Table~\ref{tab:piq-full-app}); Tables~\ref{tab:main} and~\ref{tab:piq-full-app} compare single-pass single-frame (I2V) generation, whereas separate leaderboard protocols evaluate multi-sample reward reranking~\cite{yuan2026wmreward} (up to 55.10 in I2V) or multi-frame conditioning videos from which 3D simulation pipelines such as Laplace~\cite{inviscid2026laplace} estimate initial velocities (69.30). On \textbf{World Models' Last Exam}~\cite{gao2026lastexam}, Qwen3.6-27B~\cite{qwen3627judge} scores visual consistency $C_i \in [0,100]$ and task-specific measurements score physical adherence $P_i \in [0,100]$, combined as
\begin{equation}
S_i = 0.15\,C_i + 0.85\,P_i\,\mathbf{1}[C_i \ge 80].
\end{equation}
On \textbf{PhyGenBench}~\cite{meng2024phygenbench}, all 160 text-to-video prompts across Mechanics, Optics, Thermal, and Material domains are scored with the official PhyGenEval pipeline combining CLIP, VQAScore, and GPT-4o~\cite{gpt4ojudge}. On \textbf{PCVE}~\cite{yue2026videophysedit}, all 129 counterfactual clips across five physical attributes are evaluated via the official SAM2-based Physical Editing Score (Table~\ref{tab:pcve-full-app}).

\begin{table}[!ht]
\centering
{\footnotesize\tablestyle{5pt}%
\begin{tabularx}{\linewidth}{lYccYY}
\textbf{Method} & Spatial IoU$\uparrow$ & Weighted Spatial$\uparrow$ & Spatiotemporal IoU$\uparrow$ & Inverse-MSE$\uparrow$ & \textbf{Verified}$\uparrow$ \\
\shline
\multicolumn{6}{l}{\textit{Video generation baselines}} \\
FLUX 3 Large\modelcite{bfl2026flux3} & \reported{64.36} & \reported{53.25} & \reported{41.27} & \reported{45.55} & \reported{51.11} \\
Cosmos 3 Super\modelcite{cosmos3super} & \reported{57.41} & \reported{42.98} & \reported{32.48} & \reported{37.84} & \reported{42.68} \\
Seedance 2.5\modelcite{seedance25} & \reported{57.16} & \reported{42.69} & \reported{28.50} & \reported{41.34} & \reported{42.43} \\
MiniMax H3\modelcite{minimaxh3} & \reported{58.90} & \reported{40.47} & \reported{22.80} & \reported{36.98} & \reported{39.79} \\
Wan 2.2-14B\modelcite{wan22} & \reported{51.10} & \reported{28.50} & \reported{20.50} & \reported{28.90} & \reported{32.20} \\
\midrule
\multicolumn{6}{l}{\textit{Controlled baselines}} \\
GPT-6.2-Sol + Blender\modelcite{oai62as} & 61.78 & 49.49 & 48.13 & 10.03 & 42.36$^{\dagger}$ \\
GPT-6.2-Sol + Blender + MiniMax H3 Turbo\modelcite{oai62as,minimaxh3} & 60.55 & 51.21 & 45.50 & 31.37 & 47.16$^{\dagger}$ \\
\midrule
\multicolumn{6}{l}{\textit{PixelWorld (pixel programming)}} \\
\rowcolor{Gray} GPT-6.3-Astra\modelcite{oai63astra} & \best{75.17} & \best{65.70} & \best{58.28} & 42.70 & \best{60.46} \\
\rowcolor{Gray} Gemini Hydrogen\modelcite{gemini4hydrogen} & 66.92 & 56.96 & 52.51 & 43.33 & 54.93 \\
\rowcolor{Gray} GPT-6.2-Astra\modelcite{oai62as} & 65.13 & 56.42 & 51.78 & 42.83 & 54.04 \\
\rowcolor{Gray} GPT-6.2-Sol\modelcite{oai62as} & 63.19 & 54.01 & 50.88 & 42.78 & 52.71 \\
\rowcolor{Gray} Claude Opus 5.5\modelcite{opus55} & 56.22 & 47.28 & 52.27 & \best{47.05} & 50.70 \\
\rowcolor{Gray} GPT-6.1-Sol\modelcite{oai61sol} & 57.41 & 47.81 & 45.78 & 42.56 & 48.39 \\
\rowcolor{Gray} Qwen4 Max\modelcite{qwen4max} & 53.39 & 43.93 & 45.81 & 40.38 & 45.88 \\
\rowcolor{Gray} MiniMax M4\modelcite{minimaxm4} & 53.23 & 43.46 & 42.61 & 40.53 & 44.96 \\
\rowcolor{Gray} Kimi K3\modelcite{kimik3} & 51.08 & 41.68 & 42.18 & 40.18 & 43.78 \\
\rowcolor{Gray} GPT-5.6-Sol\modelcite{oai56} & 49.19 & 38.87 & 37.04 & 40.79 & 41.47 \\
\rowcolor{Gray} DeepSeek-V4.1-Flash\modelcite{dsv41flash} & 41.60 & 32.85 & 40.00 & 38.18 & 38.16 \\
\rowcolor{Gray} Hunyuan HY4\modelcite{tencenthy4} & 43.78 & 34.91 & 35.42 & 36.67 & 37.69 \\
\rowcolor{Gray} GPT-5.6-Terra\modelcite{oai56} & 41.48 & 33.23 & 35.73 & 40.29 & 37.68 \\
\rowcolor{Gray} GPT-5.6-Luna\modelcite{oai56} & 39.81 & 31.23 & 35.94 & 39.13 & 36.53 \\
\end{tabularx}}

\caption{\textbf{Physics-IQ Verified submetric and overall scores across 198 test cases.} $^{\dagger}$Omits the frame-0 pixel-fidelity gate; published scores retain their original rounding.}
\label{tab:piq-full-app}
\end{table}

\begin{table}[!t]
\centering
{\footnotesize\tablestyle{2pt}%
\begin{tabularx}{\linewidth}{lYYYYYYc}
\textbf{Method} & Mass $\uparrow$ & Friction $\uparrow$ & Restitution $\uparrow$ & \shortstack{Initial\\velocity $\uparrow$} & Presence $\uparrow$ & \textbf{PES} $\uparrow$ & \shortstack{Pass rate\\(\%)} \\
\shline
\multicolumn{8}{l}{\textit{Video generation baselines}} \\
Wan 2.1-VACE\modelcite{wan21vace} & \reported{$-0.071$} & \reported{$-0.083$} & \reported{$-0.080$} & \reported{$-0.012$} & \reported{$-0.002$} & \reported{$-0.042$} & 100 \\
MiniMax H3\modelcite{minimaxh3} & \reported{$-0.249$} & \reported{$-0.258$} & \reported{$-0.267$} & \reported{$-0.127$} & \reported{0.212} & \reported{$-0.096$} & 100 \\
Seedance 2.5\modelcite{seedance25} & \reported{$-0.324$} & \reported{$-0.166$} & \reported{$-0.215$} & \reported{$-0.086$} & \reported{0.208} & \reported{$-0.087$} & 100 \\
\midrule
\multicolumn{8}{l}{\textit{Hybrid baselines (prior work)}} \\
VideoPhysEdit + Wan-Move\modelcite{yue2026videophysedit} & \reported{0.424} & \reported{0.265} & \reported{0.380} & \reported{0.490} & \reported{0.722} & \reported{0.492} & 100 \\
\midrule
\multicolumn{8}{l}{\textit{Controlled baselines}} \\
GPT-6.2-Sol + Blender\modelcite{oai62as} & 0.427 & 0.121 & $-0.289$ & 0.374 & 0.527 & 0.323 & 100 \\
GPT-6.2-Sol + Blender + MiniMax H3 Turbo\modelcite{oai62as,minimaxh3} & 0.045 & $-0.058$ & $-0.544$ & 0.350 & 0.280 & 0.098 & 100 \\
\midrule
\multicolumn{8}{l}{\textit{Control}} \\
No edit\modelcite{yue2026videophysedit} & \reported{0.000} & \reported{0.000} & \reported{0.000} & \reported{0.000} & \reported{0.000} & \reported{0.000} & 100 \\
\midrule
\multicolumn{8}{l}{\textit{PixelWorld (pixel programming)}} \\
\rowcolor{Gray} GPT-6.3-Astra\modelcite{oai63astra} & \best{0.879} & 0.638 & \best{0.548} & \best{0.793} & \best{0.875} & \best{0.788} & 100 \\
\rowcolor{Gray} Claude Opus 5.5\modelcite{opus55} & 0.801 & 0.546 & 0.493 & 0.544 & 0.778 & 0.670 & 100 \\
\rowcolor{Gray} Gemini Hydrogen\modelcite{gemini4hydrogen} & 0.824 & \best{0.751} & 0.401 & 0.687 & 0.840 & 0.746 & 100 \\
\rowcolor{Gray} GPT-6.2-Astra\modelcite{oai62as} & 0.816 & 0.707 & 0.512 & 0.672 & 0.837 & 0.745 & 100 \\
\rowcolor{Gray} GPT-6.2-Sol\modelcite{oai62as} & 0.809 & 0.676 & 0.523 & 0.715 & 0.770 & 0.729 & 100 \\
\rowcolor{Gray} GPT-6.1-Sol\modelcite{oai61sol} & 0.767 & 0.637 & 0.540 & 0.663 & 0.793 & 0.709 & 100 \\
\rowcolor{Gray} Qwen4 Max\modelcite{qwen4max} & 0.694 & 0.638 & 0.393 & 0.494 & 0.700 & 0.616 & 100 \\
\rowcolor{Gray} MiniMax M4\modelcite{minimaxm4} & 0.690 & 0.550 & 0.347 & 0.607 & 0.734 & 0.628 & 100 \\
\rowcolor{Gray} Kimi K3\modelcite{kimik3} & 0.597 & 0.415 & 0.248 & 0.375 & 0.471 & 0.451 & 100 \\
\rowcolor{Gray} GPT-5.6-Sol\modelcite{oai56} & 0.406 & 0.300 & 0.019 & 0.245 & 0.386 & 0.312 & 100 \\
\rowcolor{Gray} DeepSeek-V4.1-Flash\modelcite{dsv41flash} & 0.249 & 0.149 & $-0.061$ & 0.274 & 0.348 & 0.235 & 100 \\
\rowcolor{Gray} Hunyuan HY4\modelcite{tencenthy4}$^{*}$ & 0.342 & 0.223 & 0.227 & 0.222 & 0.267 & 0.265 & 78.3 \\
\rowcolor{Gray} GPT-5.6-Terra\modelcite{oai56} & 0.237 & 0.385 & $-0.028$ & 0.249 & 0.388 & 0.280 & 100 \\
\rowcolor{Gray} GPT-5.6-Luna\modelcite{oai56} & 0.187 & 0.161 & 0.140 & 0.155 & 0.388 & 0.229 & 100 \\
\end{tabularx}}

\caption{\textbf{PCVE Physical Editing Scores across five edited attributes on 129 clips.} $^{*}$Includes failed submissions scored as 0.}
\label{tab:pcve-full-app}
\end{table}

\subsection{Embodied Video Generation}
\label{app:embodied-examples}
On \textbf{RBench Common Manipulation}~\cite{deng2026rbench}, GPT-6.1-Sol~\cite{oai61sol} uniformly scores all 50 tasks across five rubric dimensions normalized to $[0,1]$ (Table~\ref{tab:embodied-rbench}). On \textbf{RoboJudge}~\cite{ma2026robojudge}, the official evaluator scores physical adherence (PA) and instruction alignment (IA) across the 50 shared tasks (Table~\ref{tab:embodied-robojudge}). On \textbf{WorldArena2}~\cite{li2026worldarena2}, Track~1 averages the 11 reference-free components of EWMScore across all 1,000 episodes (instruction following, interaction quality, perspectivity, imaging quality, aesthetics, subject and background consistency, photometric and motion smoothness, dynamic degree, and optical flow), excluding the four metrics requiring unreleased ground-truth videos.

\begin{table}[!ht]
\centering
{\footnotesize\tablestyle{4pt}%
\begin{tabularx}{\linewidth}{lYYYYYY}
\textbf{Method} & Action $\uparrow$ & Task $\uparrow$ & Object $\uparrow$ & Manipulator $\uparrow$ & Anomaly $\uparrow$ & \textbf{Overall} $\uparrow$ \\
\shline
\multicolumn{7}{l}{\textit{Video generation baselines}} \\
MiniMax H3\modelcite{minimaxh3} & 0.255 & 0.575 & 0.445 & 0.515 & 0.255 & 0.325 \\
Cosmos 3 Super\modelcite{cosmos3super} & 0.220 & 0.460 & 0.450 & 0.375 & 0.235 & 0.254 \\
Wan 2.2 TI2V-5B\modelcite{wan22} & 0.090 & 0.155 & 0.220 & 0.225 & 0.075 & 0.067 \\
\midrule
\multicolumn{7}{l}{\textit{PixelWorld (pixel programming)}} \\
\rowcolor{Gray} GPT-6.3-Astra\modelcite{oai63astra} & \textbf{0.360} & \textbf{0.665} & \textbf{0.575} & \textbf{0.565} & \textbf{0.400} & \textbf{0.439} \\
\rowcolor{Gray} GPT-6.2-Sol\modelcite{oai62as} & 0.210 & 0.560 & 0.465 & 0.410 & 0.220 & 0.283 \\
\rowcolor{Gray} MiniMax M4\modelcite{minimaxm4} & 0.135 & 0.270 & 0.305 & 0.260 & 0.100 & 0.119 \\
\end{tabularx}}

\caption{\textbf{RBench Common Manipulation submetric and overall scores across 50 tasks.}}
\label{tab:embodied-rbench}
\end{table}

\begin{table}[!ht]
\centering
{\footnotesize%
\begin{tabularx}{\linewidth}{lYYY}
\textbf{Method} & PA $\uparrow$ & IA $\uparrow$ & \textbf{Overall} $\uparrow$ \\
\shline
\multicolumn{4}{l}{\textit{Video generation baselines}} \\
MiniMax H3\modelcite{minimaxh3} & \reported{3.436} & \reported{3.996} & \reported{3.716} \\
Cosmos 3 Super\modelcite{cosmos3super} & \reported{3.372} & \reported{3.623} & \reported{3.497} \\
Wan 2.2 TI2V-5B\modelcite{wan22} & \reported{2.656} & \reported{2.512} & \reported{2.584} \\
\midrule
\multicolumn{4}{l}{\textit{PixelWorld (pixel programming)}} \\
\rowcolor{Gray} GPT-6.3-Astra\modelcite{oai63astra} & 3.620 & \textbf{4.600} & \textbf{4.110} \\
\rowcolor{Gray} GPT-6.2-Sol\modelcite{oai62as} & \textbf{3.700} & 3.980 & 3.840 \\
\end{tabularx}}

\caption{\textbf{RoboJudge physical adherence (PA), instruction alignment (IA), and overall scores across 50 tasks.}}
\label{tab:embodied-robojudge}
\end{table}

\FloatBarrier
\subsection{Physical Image Generation and Editing}
\label{app:image-portfolio}
On \textbf{PhyEditBench}~\cite{guo2026phyeditbench}, GPT-6.1-Sol~\cite{oai61sol} uniformly scores all 238 TypeE edits across scene consistency, instruction following, physical plausibility, and image quality on a 1--10 scale (weighted $0.2, 0.3, 0.4, 0.1$; Table~\ref{tab:phyedit-components}). On \textbf{OmniPhys}~\cite{xu2026omniphys}, all 274 text-to-image prompts at $1024\times1024$ are evaluated under the official Joint metric with Qwen2.5-VL-72B-Instruct~\cite{qwenvl72}.

\begin{table}[!ht]
\centering
{\footnotesize\tablestyle{4pt}%
\begin{tabularx}{\linewidth}{lYYYYY}
\textbf{Method} & Consistency $\uparrow$ & Instruction $\uparrow$ & Physical $\uparrow$ & Quality $\uparrow$ & \textbf{Overall} $\uparrow$ \\
\shline
\multicolumn{6}{l}{\textit{Image diffusion models}} \\
Qwen-Image 2.1\modelcite{qwenimg21} & 8.77 & 5.26 & 5.62 & \best{8.61} & 6.44 \\
MiniMax H3 Image\modelcite{h3image} & 8.76 & 6.63 & 7.51 & 8.54 & 7.60 \\
\midrule
\multicolumn{6}{l}{\textit{PixelWorld (pixel programming)}} \\
\rowcolor{Gray} GPT-6.3-Astra\modelcite{oai63astra} & 9.63 & \best{7.18} & \best{8.39} & 8.18 & \best{8.25} \\
\rowcolor{Gray} GPT-6.2-Astra\modelcite{oai62as} & \best{9.64} & 6.90 & 8.11 & 7.86 & 8.03 \\
\rowcolor{Gray} GPT-6.2-Sol\modelcite{oai62as} & 9.63 & 6.76 & 8.13 & 7.78 & 7.99 \\
\rowcolor{Gray} Gemini Hydrogen\modelcite{gemini4hydrogen} & 9.39 & 6.59 & 7.88 & 7.59 & 7.77 \\
\rowcolor{Gray} GPT-6.1-Sol\modelcite{oai61sol} & 9.60 & 6.52 & 7.83 & 7.56 & 7.76 \\
\rowcolor{Gray} Claude Opus 5.5\modelcite{opus55} & 9.50 & 6.42 & 7.88 & 7.58 & 7.73 \\
\rowcolor{Gray} DeepSeek-V4.1-Flash\modelcite{dsv41flash} & 8.93 & 5.33 & 5.90 & 7.00 & 6.45 \\
\end{tabularx}}

\caption{\textbf{PhyEditBench TypeE submetric and overall scores across 238 test edits.}}
\label{tab:phyedit-components}
\end{table}

\clearpage
\section{Additional Analyses and Ablations}
\label{app:analysis-tables}

\subsection{Program-to-Physics Probe and Trajectory Audit}
\label{app:trace-analysis}
Table~\ref{tab:program-probe-full} reports per-scene blind outcome recovery and trajectory diagnoses across the 24 stratified Physics-IQ scenarios in Section~\ref{sec:program-probe} (six scenarios per regime). In the blind probe, GPT-6.2-Sol selects among four physical outcomes plus abstention from the prompt alone, raw \texttt{generate.py}, or AST-anonymized code without visual frames, while a ground-truth-referenced audit assigns each rollout to \emph{Aligned}, \emph{Param.}, \emph{Struct.}, or \emph{RGB} (prioritizing \emph{Struct.} $>$ \emph{Param.} $>$ \emph{RGB} $>$ \emph{Aligned}). For Figure~\ref{fig:model-behavior}B, all 264 scripts across the 66 Physics-IQ scenes and four backbones are classified via AST-assisted inspection into explicit physical simulation or heuristic image-space synthesis.

\begin{table}[!ht]
\centering
{\footnotesize\renewcommand{\arraystretch}{1.1}\tablestyle{3.2pt}%
\begin{tabularx}{\linewidth}{llYYYYY}
\textbf{Case} & \textbf{Scenario (Regime)} & \textbf{Prompt} & \textbf{DeepSeek-V4.1} & \textbf{Gemini Hydrogen} & \textbf{Claude Opus 5.5} & \textbf{GPT-6.3-Astra} \\
\shline
0019 & \texttt{ball-ramp} (Gravity) & $\times$ & $\times$/$\times$ (Struct.) & \checkmark/\checkmark~(RGB) & \checkmark/\checkmark~(Aligned) & \checkmark/\checkmark~(Struct.) \\
0022 & \texttt{ball-rolls-off} (Gravity) & $\times$ & $\times$/$\times$ (Struct.) & \checkmark/\checkmark~(Param.) & \checkmark/\checkmark~(Param.) & \checkmark/\checkmark~(Aligned) \\
0104 & \texttt{marble-run-x} (Gravity) & $\times$ & $\times$/$\times$ (Struct.) & \checkmark/\checkmark~(RGB) & $\times$/\checkmark (RGB) & \checkmark/\checkmark~(Aligned) \\
0173 & \texttt{stable-blocks} (Gravity) & $\times$ & \checkmark/\checkmark~(Aligned) & \checkmark/\checkmark~(Aligned) & \checkmark/\checkmark~(Aligned) & \checkmark/\checkmark~(Aligned) \\
0181 & \texttt{unstable-block-stack} (Gravity) & $\times$ & $\times$/$\times$ (Struct.) & \checkmark/\checkmark~(Aligned) & \checkmark/\checkmark~(Aligned) & \checkmark/\checkmark~(Aligned) \\
0001 & \texttt{ball-and-block-fall} (Gravity) & $\times$ & \checkmark/\checkmark~(Param.) & \checkmark/\checkmark~(Aligned) & \checkmark/\checkmark~(Aligned) & \checkmark/\checkmark~(Aligned) \\
0009 & \texttt{ball-hits-duck} (Collision) & $\times$ & $\times$/$\times$ (Struct.) & \checkmark/\checkmark~(Struct.) & \checkmark/\checkmark~(Struct.) & \checkmark/\checkmark~(Aligned) \\
0029 & \texttt{ball-train} (Collision) & $\times$ & \checkmark/\checkmark~(Param.) & \checkmark/\checkmark~(Struct.) & \checkmark/\checkmark~(Param.) & \checkmark/\checkmark~(Aligned) \\
0179 & \texttt{two-balls-pass} (Collision) & $\times$ & \checkmark/\checkmark~(Param.) & \checkmark/\checkmark~(RGB) & \checkmark/\checkmark~(Param.) & \checkmark/\checkmark~(Aligned) \\
0197 & \texttt{weight-protects-duck} (Collision) & $\times$ & \checkmark/\checkmark~(RGB) & \checkmark/$\times$ (Param.) & \checkmark/\checkmark~(Param.) & \checkmark/\checkmark~(Param.) \\
0050 & \texttt{dominos-with-space} (Collision) & $\times$ & $\times$/$\times$ (Struct.) & \checkmark/\checkmark~(Param.) & \checkmark/\checkmark~(Param.) & \checkmark/\checkmark~(Aligned) \\
0056 & \texttt{duck-and-dominos} (Collision) & $\times$ & \checkmark/$\times$ (Struct.) & \checkmark/\checkmark~(Param.) & \checkmark/\checkmark~(RGB) & \checkmark/\checkmark~(RGB) \\
0145 & \texttt{roll-behind-box} (Coupled) & $\times$ & \checkmark/\checkmark~(Param.) & \checkmark/\checkmark~(Param.) & \checkmark/\checkmark~(Param.) & \checkmark/\checkmark~(Aligned) \\
0149 & \texttt{roll-front-box} (Coupled) & $\times$ & \checkmark/$\times$ (Param.) & \checkmark/\checkmark~(RGB) & \checkmark/$\times$ (Aligned) & \checkmark/\checkmark~(Aligned) \\
0161 & \texttt{single-cradle} (Coupled) & $\times$ & \checkmark/\checkmark~(RGB) & \checkmark/\checkmark~(Param.) & \checkmark/\checkmark~(Param.) & \checkmark/\checkmark~(Aligned) \\
0053 & \texttt{double-cradle} (Coupled) & \checkmark & \checkmark/\checkmark~(Param.) & \checkmark/\checkmark~(Param.) & \checkmark/\checkmark~(Aligned) & \checkmark/\checkmark~(Param.) \\
0101 & \texttt{magnet-wrench} (Coupled) & $\times$ & $\times$/$\times$ (Struct.) & $\times$/$\times$ (Struct.) & \checkmark/\checkmark~(Param.) & \checkmark/\checkmark~(Param.) \\
0095 & \texttt{magnet-domino} (Coupled) & \checkmark & $\times$/$\times$ (Struct.) & \checkmark/\checkmark~(Param.) & \checkmark/\checkmark~(Param.) & \checkmark/\checkmark~(Aligned) \\
0190 & \texttt{weight-on-paper} (Deformable) & $\times$ & $\times$/$\times$ (Struct.) & \checkmark/\checkmark~(Aligned) & \checkmark/\checkmark~(Aligned) & \checkmark/\checkmark~(Param.) \\
0188 & \texttt{weight-on-ceramic} (Deformable) & $\times$ & \checkmark/\checkmark~(Aligned) & $\times$/\checkmark (Aligned) & \checkmark/\checkmark~(Aligned) & \checkmark/\checkmark~(Aligned) \\
0043 & \texttt{cut-paper} (Deformable) & $\times$ & \checkmark/\checkmark~(Param.) & \checkmark/\checkmark~(Param.) & \checkmark/\checkmark~(Aligned) & \checkmark/\checkmark~(Aligned) \\
0126 & \texttt{mug-breaks} (Deformable) & $\times$ & $\times$/$\times$ (Struct.) & $\times$/$\times$ (Struct.) & \checkmark/\checkmark~(Param.) & \checkmark/\checkmark~(Param.) \\
0143 & \texttt{potato-in-water} (Deformable) & $\times$ & $\times$/$\times$ (Struct.) & \checkmark/\checkmark~(RGB) & \checkmark/\checkmark~(RGB) & \checkmark/\checkmark~(Aligned) \\
0089 & \texttt{liquid-overfill} (Deformable) & $\times$ & $\times$/$\times$ (Struct.) & \checkmark/\checkmark~(RGB) & \checkmark/\checkmark~(Param.) & \checkmark/\checkmark~(Aligned) \\
\midrule
\multicolumn{2}{l}{\textbf{Outcome QA accuracy (AST / Raw, \%) $\uparrow$}} & 8.3 & 50.0 / 41.7 & 87.5 / 87.5 & 95.8 / 95.8 & \textbf{100.0 / 100.0} \\
\multicolumn{2}{l}{\textbf{Explicit simulation share, 24-scene subset (\%)}} & \deemph{--} & 37.5 & \textbf{83.3} & 75.0 & 70.8 \\
\multicolumn{2}{l}{\textbf{Aligned trajectory share (\%) $\uparrow$}} & \deemph{--} & 8.3 & 20.8 & 37.5 & \textbf{70.8} \\
\multicolumn{2}{l}{\textbf{Parameter calibration error share (\%) $\downarrow$}} & \deemph{--} & 29.2 & 37.5 & 45.8 & \textbf{20.8} \\
\multicolumn{2}{l}{\textbf{Structural physics error share (\%) $\downarrow$}} & \deemph{--} & 54.2 & 16.7 & \textbf{4.2} & \textbf{4.2} \\
\multicolumn{2}{l}{\textbf{RGB synthesis error share (\%) $\downarrow$}} & \deemph{--} & 8.3 & 25.0 & 12.5 & \textbf{4.2} \\
\end{tabularx}}

\caption{\textbf{Blind outcome recovery (AST / Raw) and primary trajectory diagnosis across 24 stratified Physics-IQ scenarios.}}
\label{tab:program-probe-full}
\end{table}

\clearpage
\subsection{Programmatic Perception Without Visual Tokens}
Tables~\ref{tab:pixel-probe-7llm} and~\ref{tab:visual-access-full} report probing statistics, benchmark accuracy, and per-video API costs behind Section~\ref{sec:visual-access-ablation}, where pre-render probes count image-inspection scripts executed prior to the first complete render under \emph{w/o vision} and PhyGenBench uses uniform GPT-6.1-Sol multiple-choice scoring.

\begin{table}[!ht]
\centering
\footnotesize\tablestyle{4.2pt}
\begin{tabularx}{\linewidth}{lYYYYYYYY}
& \multicolumn{3}{c}{\textbf{Physics-IQ 2D Spatial IoU (\%)}} & \multicolumn{2}{c}{\textbf{Pre-render probing}} & \multicolumn{3}{c}{\textbf{Python-only tool share (\%)}}\\
\textbf{Model} & \textbf{w/o vis.} & \textbf{w/ vis.} & \textbf{$\Delta$ IoU} & \textbf{Probes} & \textbf{Stdout} & \textbf{ASCII} & \textbf{Mask} & \textbf{Edge / ROI}\\
\shline
GPT-6.3-Astra\modelcite{oai63astra} & \best{74.72} & \best{75.17} & $\boldsymbol{-0.45}$ & 15.0 & $21.0\text{k}$ & 99.5 & 89.4 & 80.8 / 58.6\\
GPT-6.2-Sol\modelcite{oai62as} & 56.67 & 63.19 & $-6.52$ & 11.0 & $21.4\text{k}$ & 98.5 & 82.8 & 65.2 / 61.6\\
GPT-6.1-Sol\modelcite{oai61sol} & 51.33 & 57.41 & $-6.09$ & 11.0 & $18.6\text{k}$ & 98.0 & 92.4 & 52.0 / 68.2\\
GPT-5.6-Sol\modelcite{oai56} & 44.04 & 49.19 & $-5.16$ & 11.0 & $10.2\text{k}$ & 93.4 & 97.5 & 72.2 / 34.8\\
GPT-5.6-Terra\modelcite{oai56} & 35.08 & 41.48 & $-6.40$ & 7.0 & $8.7\text{k}$ & 97.0 & 94.9 & 62.1 / 22.7\\
GPT-5.6-Luna\modelcite{oai56} & 34.37 & 39.81 & $-5.45$ & 16.0 & $14.8\text{k}$ & 93.9 & 92.4 & 49.5 / 26.3\\
DeepSeek-V4.1-Flash\modelcite{dsv41flash} & 34.18 & 41.60 & $-7.42$ & 51.5 & $31.7\text{k}$ & 98.5 & 98.5 & 92.9 / 88.4\\
\end{tabularx}
\caption{\textbf{Programmatic-perception probing statistics across seven LLMs on Physics-IQ} (median probes and \texttt{stdout} tokens; $\Delta$IoU is computed from unrounded scores).}
\label{tab:pixel-probe-7llm}
\end{table}

\begin{table}[!ht]
\centering
{\footnotesize\tablestyle{1.2pt}%
\begin{tabularx}{\linewidth}{llYYYYYYYYYYYYYY}
\multirow{2}{*}{\textbf{Benchmark}} & \multirow{2}{*}{\textbf{Setting}} & \multicolumn{2}{c}{\textbf{6.3 Astra}} & \multicolumn{2}{c}{\textbf{6.2 Sol}} & \multicolumn{2}{c}{\textbf{6.1 Sol}} & \multicolumn{2}{c}{\textbf{5.6 Sol}} & \multicolumn{2}{c}{\textbf{5.6 Terra}} & \multicolumn{2}{c}{\textbf{5.6 Luna}} & \multicolumn{2}{c}{\textbf{DeepSeek}} \\
 & & Score & \$/vid & Score & \$/vid & Score & \$/vid & Score & \$/vid & Score & \$/vid & Score & \$/vid & Score & \$/vid \\
\shline
\multirow{2}{*}{Physics-IQ} & w/o vision & 58.41 & 2.254 & 47.21 & 0.545 & 44.20 & 0.370 & 37.85 & 1.054 & 34.40 & 0.265 & 33.81 & 0.045 & 34.18 & 0.177 \\
 & w/ vision & \textbf{60.46} & 1.906 & \textbf{52.71} & 0.533 & \textbf{48.39} & 1.260 & \textbf{41.47} & 1.239 & \textbf{37.68} & 0.172 & \textbf{36.53} & 0.026 & \textbf{38.16} & 0.105$^{\ddagger}$ \\
\midrule
\multirow{2}{*}{PhyGenBench MCQ} & w/o vision & 0.715 & 1.205 & 0.715 & 0.409 & 0.704 & 0.196 & 0.690 & 0.514 & \textbf{0.640} & 0.122 & \textbf{0.629} & 0.015 & \textbf{0.633} & 0.075 \\
 & w/ vision & \textbf{0.729} & 1.424 & \textbf{0.738} & 0.331 & \textbf{0.731} & 0.275 & \textbf{0.692} & 0.639 & 0.633 & 0.122 & 0.623 & 0.016 & 0.600 & 0.078 \\
\midrule
\multirow{2}{*}{PCVE} & w/o vision & \textbf{0.815} & 2.196 & 0.716 & 0.911 & 0.646 & 0.508 & 0.308 & 1.509 & 0.234 & 0.400 & 0.161 & 0.095 & 0.182 & 0.260 \\
 & w/ vision & 0.788 & 1.844 & \textbf{0.729} & 0.641 & \textbf{0.709} & 0.631 & \textbf{0.312} & 1.547 & \textbf{0.280} & 0.486 & \textbf{0.229} & 0.097 & \textbf{0.235} & 0.249$^{\ddagger}$ \\
\end{tabularx}}

\caption{\textbf{Benchmark scores and Standard-API cost per video (USD) with and without visual tokens} (bold marks the higher score within each w/o- vs.\ w/-vision pair; $^{\ddagger}$as in Table~\ref{tab:token-cache-usage}).}
\label{tab:visual-access-full}\label{tab:visual-access}
\end{table}

\subsection{Reasoning Effort and Output Specification Sensitivity}
\label{app:resolution-ablation}
Tables~\ref{tab:reasoning-full} and~\ref{tab:compute-full} report Physics-IQ Verified accuracy across reasoning effort tiers (\emph{Low / Medium} denotes Low for Claude Opus~5.5 and DeepSeek-V4.1-Flash and Medium for GPT models) and across output resolutions (480p--1080p) and frame rates (12--48\,FPS).

\begin{table}[!ht]
\centering
\renewcommand{\arraystretch}{1.15}
\setlength{\tabcolsep}{11pt}
{\footnotesize
\begin{tabular}{lcccccccc}
 & \multicolumn{2}{c}{\textbf{GPT-6.3-Astra}} & \multicolumn{2}{c}{\textbf{Claude Opus 5.5}} & \multicolumn{2}{c}{\textbf{GPT-6.2-Sol}} & \multicolumn{2}{c}{\textbf{GPT-6.1-Sol}} \\
\textbf{Reasoning} & Score$\uparrow$ & \$/vid$\downarrow$ & Score$\uparrow$ & \$/vid$\downarrow$ & Score$\uparrow$ & \$/vid$\downarrow$ & Score$\uparrow$ & \$/vid$\downarrow$ \\
\shline
Low / Medium & 57.19 & 0.810 & 48.57 & 0.717 & 52.72 & 0.258 & 45.49 & 0.043 \\
\rowcolor{Gray} High & \textbf{60.46} & 1.906 & 50.70 & 1.152 & 52.71 & 0.533 & 48.39 & 1.260 \\
Higher / Xhigh & 59.93 & 3.294 & \textbf{55.07} & 4.811 & \textbf{53.25} & 0.765 & \textbf{50.22} & 0.526 \\[2.5mm]
 & \multicolumn{2}{c}{\textbf{GPT-5.6-Sol}} & \multicolumn{2}{c}{\textbf{GPT-5.6-Terra}} & \multicolumn{2}{c}{\textbf{GPT-5.6-Luna}} & \multicolumn{2}{c}{\textbf{DeepSeek-V4.1-Flash}} \\
\textbf{Reasoning} & Score$\uparrow$ & \$/vid$\downarrow$ & Score$\uparrow$ & \$/vid$\downarrow$ & Score$\uparrow$ & \$/vid$\downarrow$ & Score$\uparrow$ & \$/vid$\downarrow$ \\
\shline
Low / Medium & 40.07 & 0.208 & 36.11 & 0.078 & 34.21 & 0.006 & 35.02 & 0.084 \\
\rowcolor{Gray} High & 41.47 & 1.239 & 37.68 & 0.172 & 36.53 & 0.026 & \textbf{38.16} & 0.105$^{\ddagger}$ \\
Higher / Xhigh & \textbf{41.62} & 1.352 & \textbf{39.14} & 0.564 & \textbf{37.16} & 0.066 & 37.92 & 0.262 \\
\end{tabular}}

\caption{\textbf{Reasoning effort scaling and Standard-API cost per video (USD) on Physics-IQ} (shaded: default High; $^{\ddagger}$as in Table~\ref{tab:token-cache-usage}).}
\label{tab:reasoning-full}
\end{table}

\begin{table}[!ht]
\centering
\renewcommand{\arraystretch}{1.15}
\setlength{\tabcolsep}{6pt}
{\footnotesize%
\begin{tabular}{llcccccc}
\textbf{Factor} & \textbf{Setting} & \textbf{GPT-6.2-Sol} & \textbf{GPT-6.1-Sol} & \textbf{GPT-5.6-Sol} & \textbf{GPT-5.6-Terra} & \textbf{GPT-5.6-Luna} & \textbf{DeepSeek-V4.1-Flash} \\
\shline
\rowcolor{Gray} Default & 720p / 24 FPS & 52.71 & \textbf{48.39} & 41.47 & 37.68 & 36.53 & \textbf{38.16} \\
\midrule
\multirow{2}{*}{Resolution} & 480p & 51.65 & 46.27 & 41.43 & 37.25 & 37.19 & 36.11 \\
 & 1080p & \textbf{54.27} & 47.21 & 41.60 & 38.28 & 38.04 & 37.49 \\
\midrule
\multirow{2}{*}{Frame rate} & 12 FPS & 52.86 & 48.26 & 40.62 & 38.28 & 37.77 & 36.77 \\
 & 48 FPS & 53.74 & 48.36 & \textbf{42.01} & \textbf{39.58} & \textbf{38.65} & 37.18 \\
\end{tabular}}

\caption{\textbf{Sensitivity to output resolution and frame rate on Physics-IQ} (shaded: default 720p / 24\,FPS).}
\label{tab:compute-full}
\end{table}

\FloatBarrier
\subsection{Visual Quality and Blind Pairwise Evaluation}
\label{app:appearance-eval}\label{app:paired}\label{app:blind-panel}
In Table~\ref{tab:visual-quality}, photographic realism is rated blindly on a 1--5 scale by GPT-6.1-Sol~\cite{oai61sol} from eight uniformly sampled frames per clip; FVD~\cite{unterthiner2018fvd} uses 16-frame I3D features against recorded Take-1 continuations on Physics-IQ and unedited source clips on PCVE; and paired PSNR~\cite{hore2010psnr} is evaluated against ground-truth target videos at $1280\times720$. In Table~\ref{tab:blind-panel}, four VLM judges across three model families independently compare randomized A/B six-frame strips from PixelWorld (GPT-6.3-Astra) and 50-step MiniMax H3 across 66 Physics-IQ scenes and 80 stratified PhyGenBench prompts, awarding an item only under a strict vote plurality.

\begin{table}[!ht]
\centering
\renewcommand{\arraystretch}{1.15}
\setlength{\tabcolsep}{10pt}
{\footnotesize
\begin{tabular}{lccccccc}
 & \multicolumn{3}{c}{\textbf{Physics-IQ} (I2V)} & \multicolumn{3}{c}{\textbf{PCVE} (V2V)} & \textbf{PhyGenBench} (T2V) \\
\textbf{Method} & \textbf{PSNR}$\uparrow$ & \textbf{FVD}$\downarrow$ & \textbf{Realism}$\uparrow$ & \textbf{PSNR}$\uparrow$ & \textbf{FVD}$\downarrow$ & \textbf{Realism}$\uparrow$ & \textbf{Realism}$\uparrow$ \\
\shline
\multicolumn{8}{l}{\textit{Video generation baseline}} \\
MiniMax H3 & 22.32 & 333.47 & \best{4.947} & 21.26 & 449.35 & \best{3.171} & \best{4.672} \\
\midrule
\multicolumn{8}{l}{\textit{PixelWorld (pixel programming)}} \\
\rowcolor{Gray} GPT-6.3-Astra & 23.26 & 252.37 & 4.770 & \best{35.03} & 441.44 & 3.062 & 3.378 \\
\rowcolor{Gray} Claude Opus 5.5 & \best{23.63} & \best{210.43} & 4.619 & 32.79 & 457.78 & 3.163 & 2.709 \\
\rowcolor{Gray} GPT-6.2-Astra & 23.39 & 255.24 & 4.684 & 34.18 & 418.18 & 3.004 & 2.728 \\
\rowcolor{Gray} GPT-6.2-Sol & 23.13 & 270.39 & 4.697 & 34.04 & 408.57 & 3.004 & 2.800 \\
\rowcolor{Gray} Gemini Hydrogen & 23.45 & 258.08 & 4.399 & 34.29 & 427.68 & 2.950 & 2.459 \\
\rowcolor{Gray} Qwen4 Max & 22.63 & 330.33 & 4.354 & 31.90 & 416.55 & 2.946 & 1.925 \\
\rowcolor{Gray} Kimi K3 & 22.45 & 378.22 & 4.210 & 31.03 & \best{384.60} & 2.934 & 1.722 \\
\rowcolor{Gray} DeepSeek-V4.1-Flash & 21.63 & 531.55 & 3.775 & 30.08 & 394.79 & 2.957 & 2.182 \\
\end{tabular}}

\caption{\textbf{Visual quality and photographic realism across video benchmarks.}}
\label{tab:visual-quality}
\end{table}

\begin{table}[!ht]
\centering
\footnotesize\tablestyle{4pt}
\begin{tabularx}{\linewidth}{lYYY}
& \textbf{Physics-IQ} & \multicolumn{2}{c}{\textbf{PhyGenBench}}\\
\textbf{Judge} & \textbf{Motion (66)} & \textbf{Physics (80)} & \textbf{Realism (80)}\\
\shline
GPT-6.1-Sol\modelcite{oai61sol} & 49 / 17 / 0 & 48 / 29 / 3 & 7 / 73 / 0\\
GPT-6.2-Sol\modelcite{oai62as} & 46 / 19 / 1 & 59 / 21 / 0 & 6 / 74 / 0\\
DeepSeek-V4.1-Flash\modelcite{dsv41flash} & 39 / 24 / 3 & 40 / 39 / 1 & 12 / 68 / 0\\
Gemini Hydrogen\modelcite{gemini4hydrogen} & 41 / 19 / 6 & 47 / 18 / 15 & 8 / 72 / 0\\
\midrule
All four judges & 45 / 15 / 6 & 44 / 20 / 16 & 6 / 73 / 1\\
Two non-GPT judges & 29 / 11 / 26 & 29 / 13 / 38 & 4 / 64 / 12\\
\end{tabularx}
\caption{\textbf{Blind pairwise VLM evaluation outcomes} (\emph{PixelWorld wins / MiniMax H3 wins / unresolved}).}
\label{tab:blind-panel}
\end{table}

\clearpage
\section{Additional Qualitative Rollouts}
\label{app:qualitative}

\subsection{Physical Video Generation and Editing}
\begin{figure}[!ht]
\centering
\includegraphics[width=0.99\linewidth]{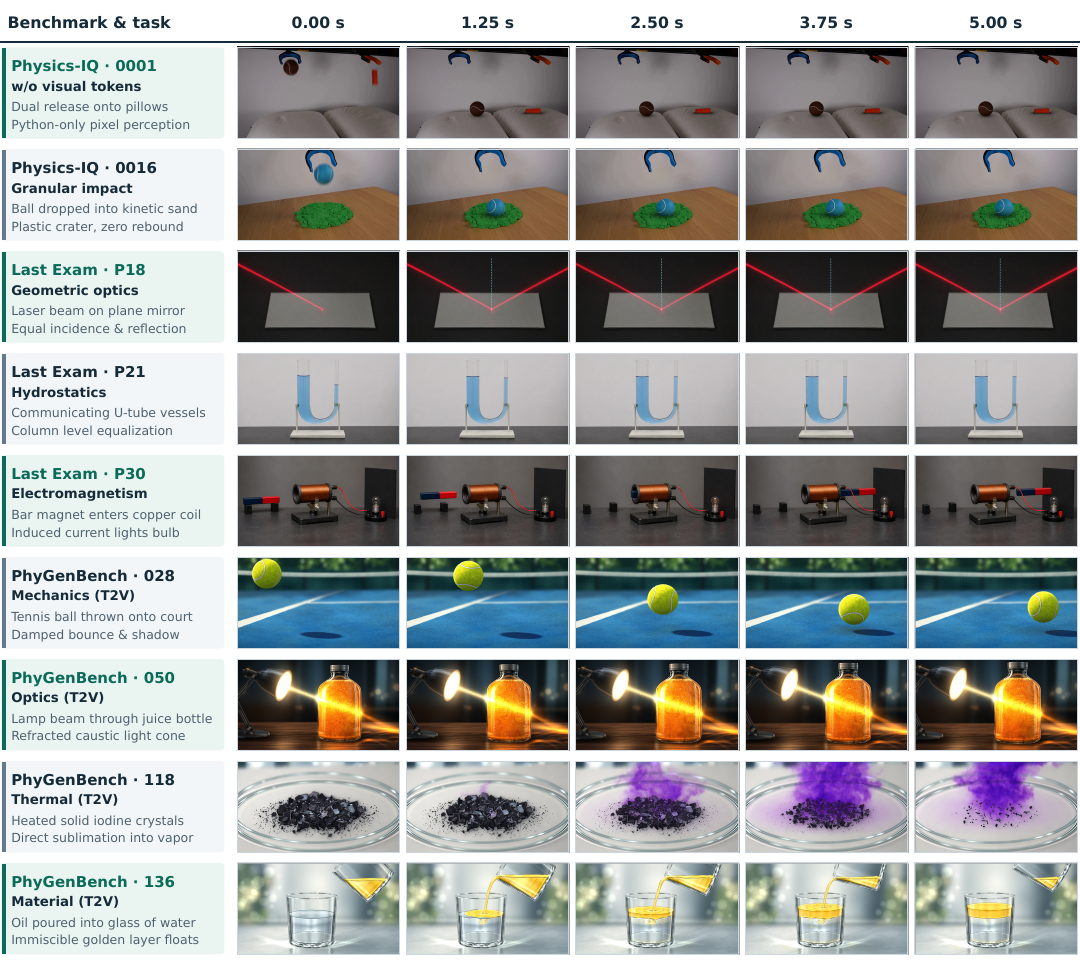}
\caption{\textbf{Additional physical video rollouts by PixelWorld (GPT-6.3-Astra)} across Physics-IQ, World Models' Last Exam, and PhyGenBench.}
\label{fig:gpt63-showcase}
\end{figure}

\clearpage
\begin{figure}[!t]
\centering
\includegraphics[width=0.96\linewidth]{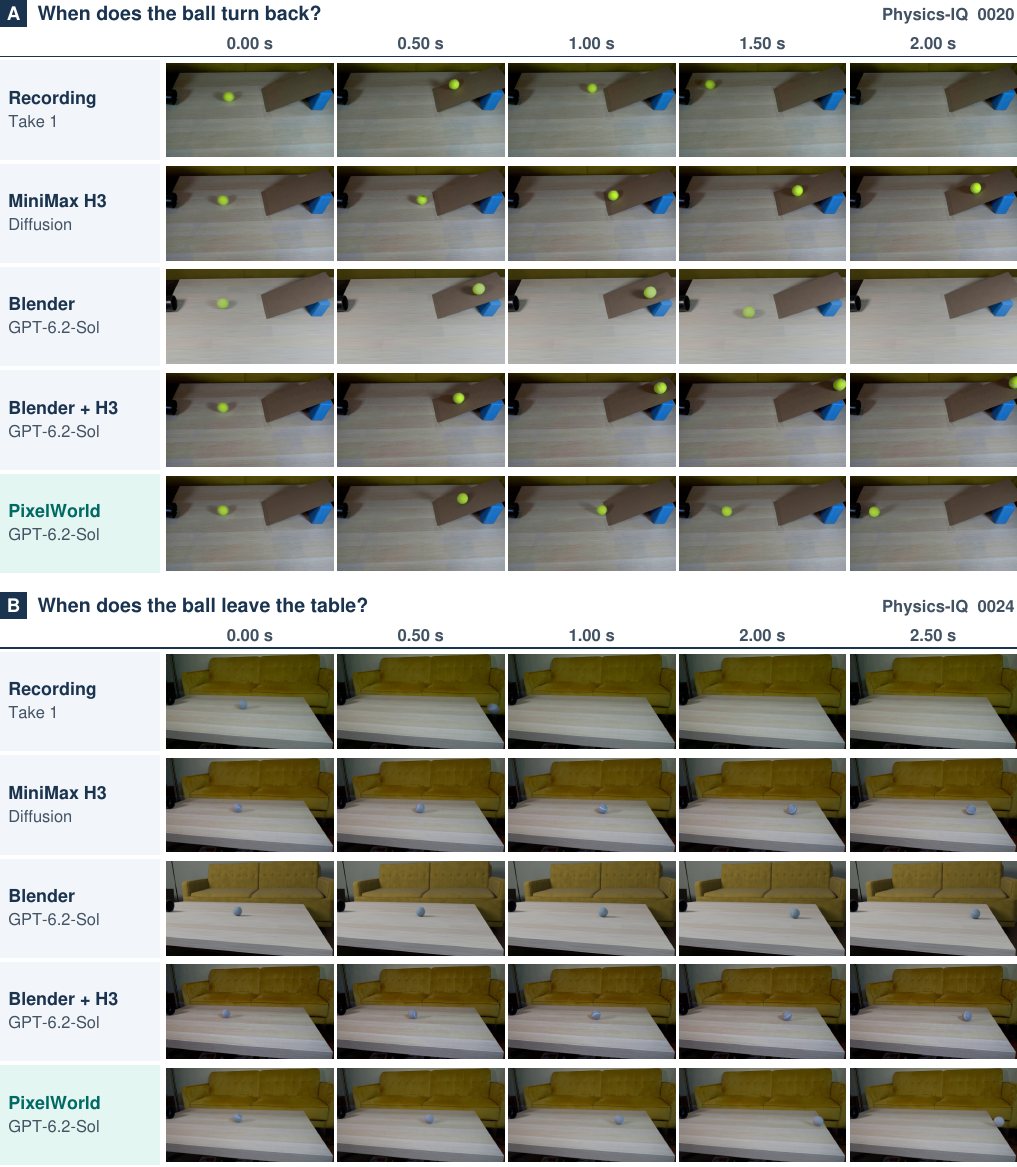}
\caption{\textbf{Controlled pipeline comparisons on Physics-IQ} under fixed GPT-6.2-Sol against MiniMax H3 and recorded ground truth.}
\label{fig:matched-motion}
\end{figure}

\clearpage
\begin{figure}[!t]
\centering
\includegraphics[width=0.96\linewidth]{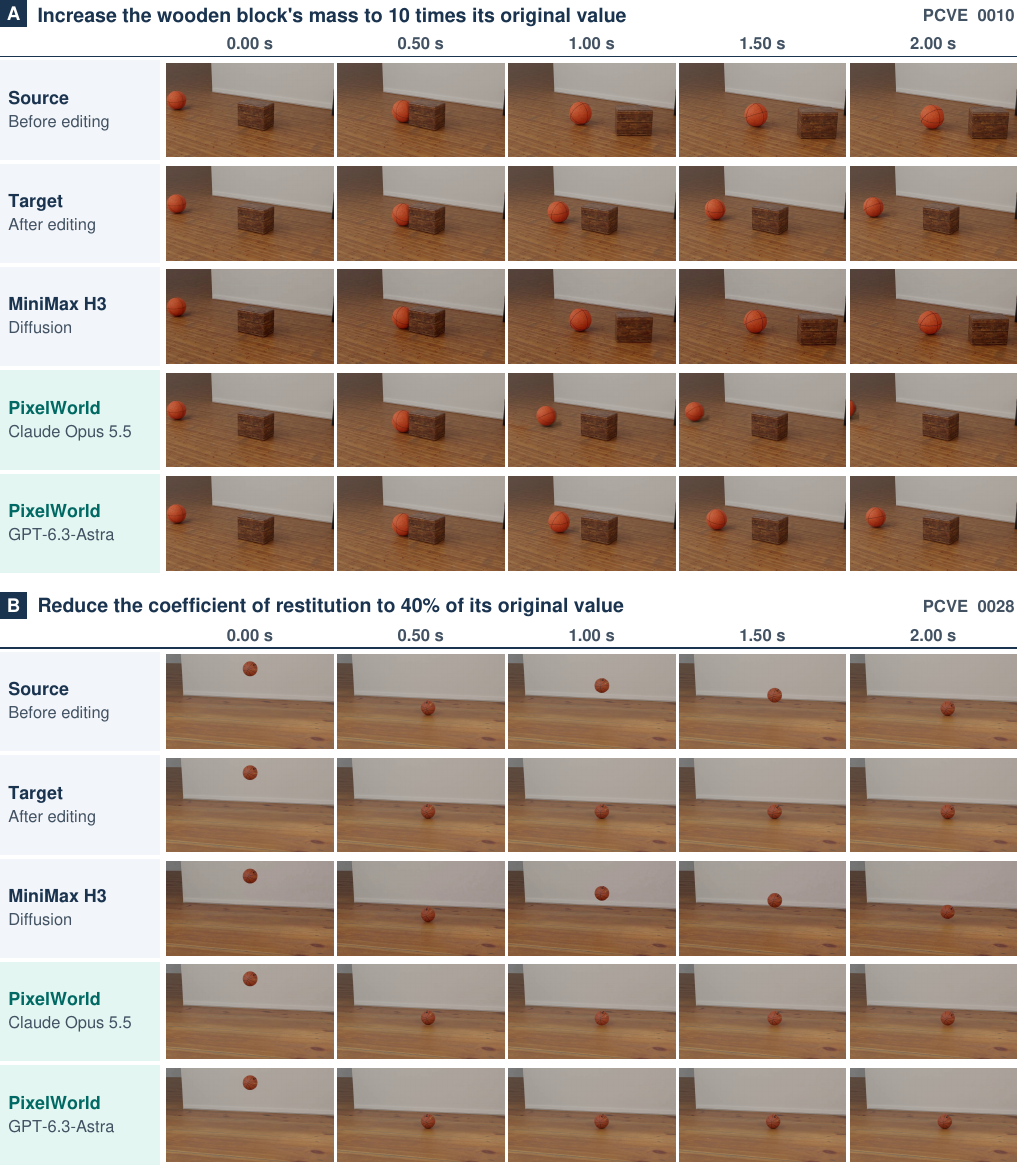}
\caption{\textbf{Counterfactual physical video editing rollouts on PCVE} comparing MiniMax H3 and PixelWorld against ground-truth targets.}
\label{fig:matched-edits}
\end{figure}

\clearpage
\subsection{Embodied Video Generation}
\begin{figure}[!ht]
\centering
\includegraphics[width=0.99\linewidth]{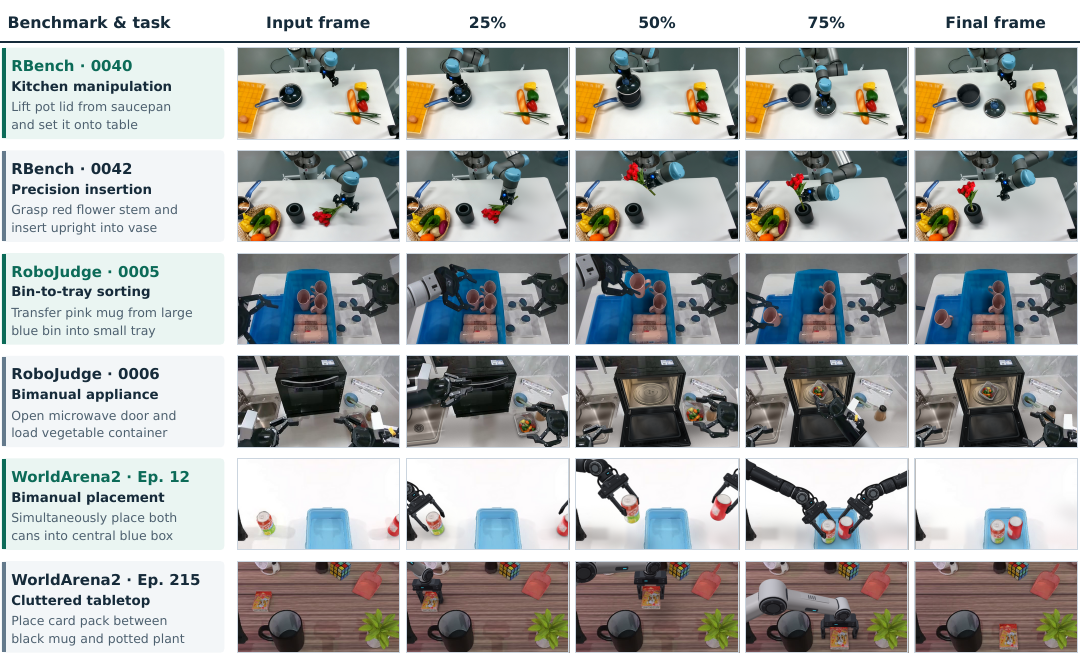}
\caption{\textbf{Additional embodied manipulation rollouts generated by PixelWorld (GPT-6.3-Astra)} across RBench, RoboJudge, and WorldArena2.}
\label{fig:embodied-environments}
\end{figure}

\clearpage
\subsection{Physical Image Generation and Editing}
\begin{figure}[!ht]
\centering
\includegraphics[width=0.99\linewidth]{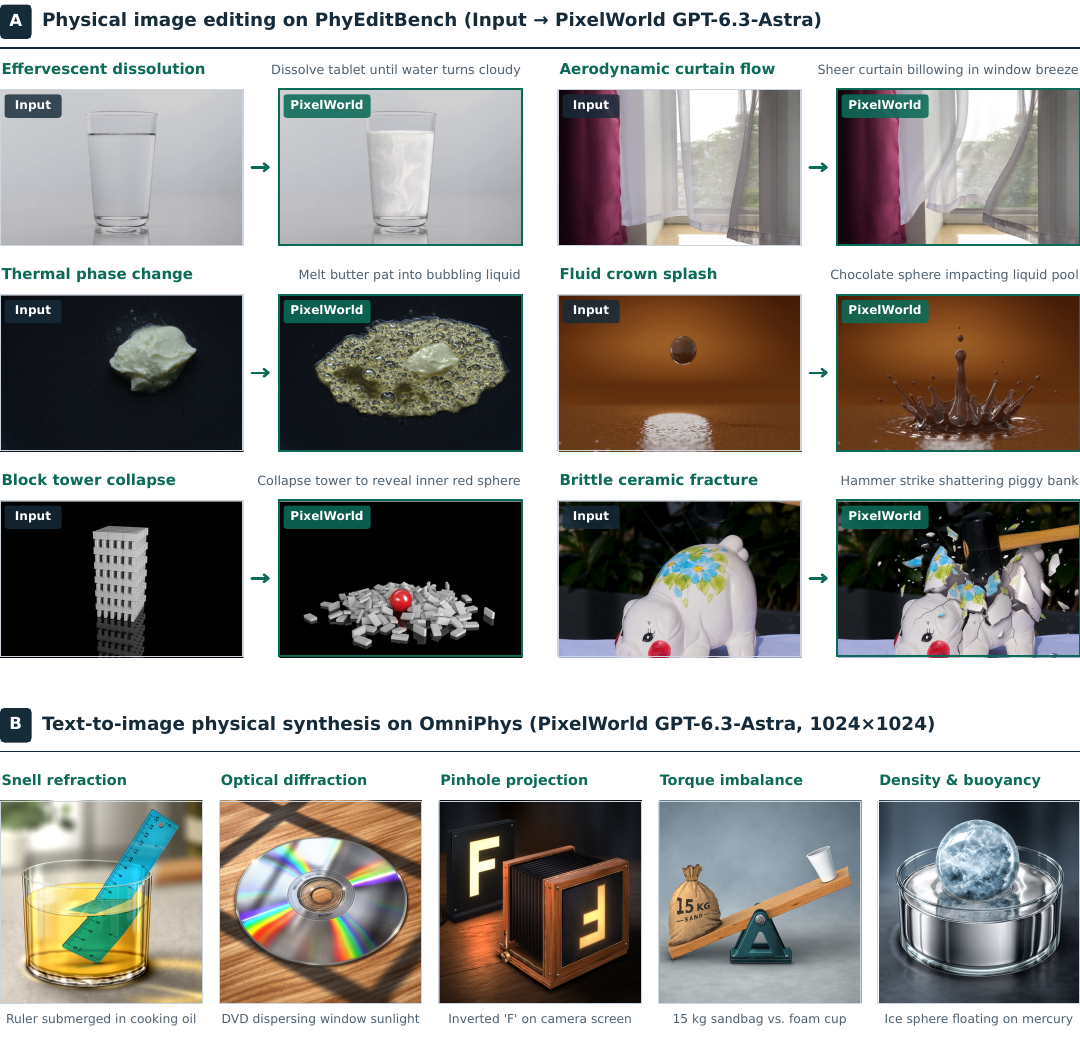}
\caption{\textbf{Additional physical image editing on PhyEditBench and text-to-image synthesis on OmniPhys} with PixelWorld (GPT-6.3-Astra).}
\label{fig:app-qual-image}
\end{figure}

\end{document}